\documentclass{article}
\usepackage{vibrics_preprint}

\usepackage{amsmath,amsfonts,bm}

\def\eqref#1{equation~\ref{#1}}

\def\1{\bm{1}}

\DeclareMathAlphabet{\mathsfit}{\encodingdefault}{\sfdefault}{m}{sl}
\SetMathAlphabet{\mathsfit}{bold}{\encodingdefault}{\sfdefault}{bx}{n}

\newcommand{\E}{\mathbb{E}}

\newcommand{\R}{\mathbb{R}}

\usepackage{microtype}
\usepackage{hyperref}
\hypersetup{hidelinks,pdftitle={Vibrics: Evaluating, Diagnosing, and Refining Video Generation Pipelines},pdfauthor={Haowen Gao, Haoran Chen, Yuexiang Xie, Can Wang, Shasha Guo, Liang Pang, Xuanrui Lin, Zhaoyang Liu, Yaliang Li, Huawei Shen, Xueqi Cheng}}
\usepackage{url}
\usepackage{xurl}
\usepackage{graphicx}
\usepackage{booktabs}
\usepackage{longtable}
\usepackage{array}
\usepackage{tabularx}
\usepackage{amsmath,amssymb}
\usepackage{enumitem}
\usepackage{wrapfig}
\usepackage{float}
\usepackage{subcaption}
\usepackage[table]{xcolor}
\definecolor{vibricsrow}{RGB}{229,239,248}
\makeatletter
\newcommand{\vibrowedge}[2]{\gdef\CT@cell@color{\CT@color{vibricsrow}\@tempdimb=#1\relax\@tempdimc=#2\relax\global\let\CT@cell@color\relax}}
\makeatother
\definecolor{revisionblue}{RGB}{0,70,170}
\newif\ifmarkrevisions
\markrevisionsfalse

\icmltitlerunning{Vibrics: Evaluating, Diagnosing, and Refining Video Pipelines}
\begin{document}
\twocolumn[
\icmltitle{Vibrics: Evaluating, Diagnosing, and Refining Video Generation Pipelines}
\icmlsetsymbol{corresponding}{*}
\begin{icmlauthorlist}
\icmlauthor{Haowen Gao}{cas,ucas}
\icmlauthor{Haoran Chen}{tongyi}
\icmlauthor{Yuexiang Xie}{tongyi}
\icmlauthor{Can Wang}{tongyi}
\icmlauthor{Shasha Guo}{cas}
\ifdefined\vibauthorbreak\vibauthorbreak\fi
\icmlauthor{Liang Pang}{cas,corresponding}
\icmlauthor{Xuanrui Lin}{tongyi}
\icmlauthor{Zhaoyang Liu}{tongyi}
\icmlauthor{Yaliang Li}{tongyi}
\icmlauthor{Huawei Shen}{cas}
\icmlauthor{Xueqi Cheng}{cas}
\end{icmlauthorlist}
\icmlaffiliation{cas}{State Key Laboratory of AI Safety, Institute of Computing Technology, CAS, Beijing, China}
\icmlaffiliation{ucas}{University of Chinese Academy of Sciences, Beijing, China}
\icmlaffiliation{tongyi}{Alibaba Token Foundry, Beijing, China}
\icmlcorrespondingauthor{Liang Pang}{pangliang@ict.ac.cn}
\vskip 0.2in
]
\printAffiliationsAndNotice{First author: gaohaowen23s@ict.ac.cn.}

\newcommand{\nannot}{40}
\newcommand{\nvideos}{1{,}000}
\newcommand{\nbenchvideos}{6{,}000}
\newcommand{\npipelines}{25}
\newcommand{\iaaF}{0.528}
\newcommand{\iaaC}{0.287}
\newcommand{\iaaU}{0.552}

\begin{figure*}[t]
\centering
\includegraphics[width=.92\textwidth]{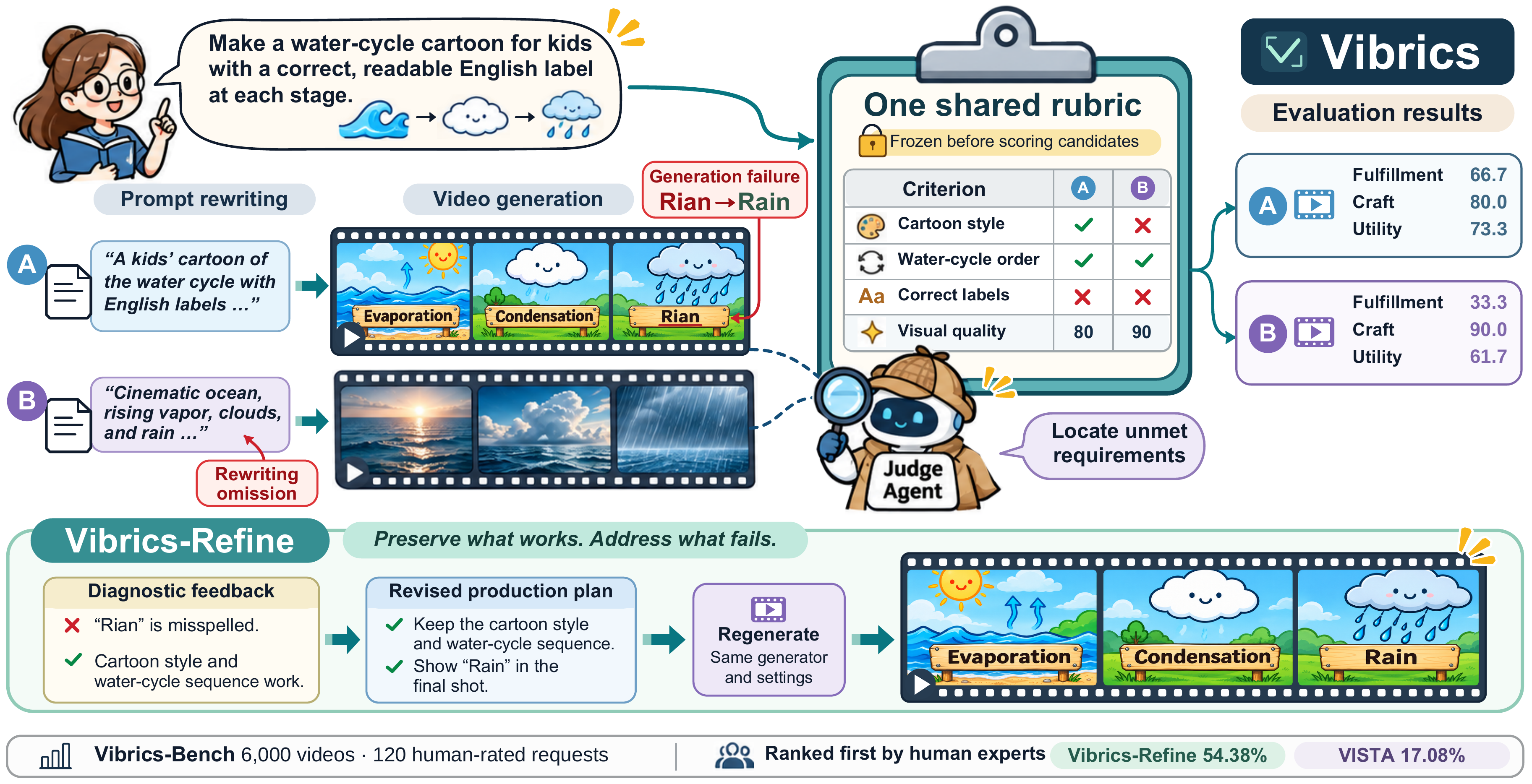}
\caption{Vibrics evaluates candidates against a shared rubric frozen before scoring. In the water-cycle example, A retains the label requirement but renders \emph{Rain} as \emph{Rian}; B's rewrite omits the requested cartoon style and labels. The Judge Agent grounds these judgments in evidence and reports Fulfillment, Craft, and Utility. Vibrics-Refine revises A's production plan, regenerates with the same generator and settings, and re-evaluates with the frozen rubric. The footer shows benchmark coverage and \mbox{expert first-place shares over 120 five-way comparisons.}}
\label{fig:overview}
\end{figure*}

\begin{abstract}
Evaluating video generation pipelines requires assessing both the quality of generated videos and how user requirements are preserved and realized across pipeline stages. Existing evaluators focus largely on final outputs, often overlooking fine-grained requirements and offering limited insight into pipeline failures. We introduce \textbf{Vibrics}, a unified framework that constructs request-specific rubrics from original requests and reference media and freezes them before examining candidates for scoring. A Judge Agent adaptively gathers evidence to assess criteria across rewritten prompts, available process traces, and generated videos. Video assessments yield Fulfillment (request satisfaction), Craft (visual quality), and their combined Utility. Informed by our analysis of human aesthetic preferences, the agent integrates criterion-level findings and audiovisual evidence into holistic judgments. Cross-stage assessments distinguish requirements lost during rewriting from those retained in the prompt but unrealized in the video. We construct \textbf{Vibrics-Bench}, crossing five prompt sources with five video generators across 240 open-ended requests covering \nbenchvideos{} videos. Across 120 requests, Vibrics achieves 74.7\% mean ordering accuracy against expert judgments. Human preferences extend beyond aggregate attribute ratings. Rubric-guided evaluation reduces repeated-score standard deviation from 0.48 to 0.13. Human and automatic evaluations reveal generator-dependent rewriting gains and larger average changes in Fulfillment than Craft. Finally, \textbf{Vibrics-Refine} uses criterion-level diagnoses to revise production plans and prompts, targeting unmet requirements while aiming to preserve successful elements. In five-way expert comparisons of regenerated videos, it achieves a first-place share of 54.4\%, more than three times the 17.1\% achieved by VISTA.
\end{abstract}

\begin{figure*}[t]
\centering
\includegraphics[width=.92\textwidth]{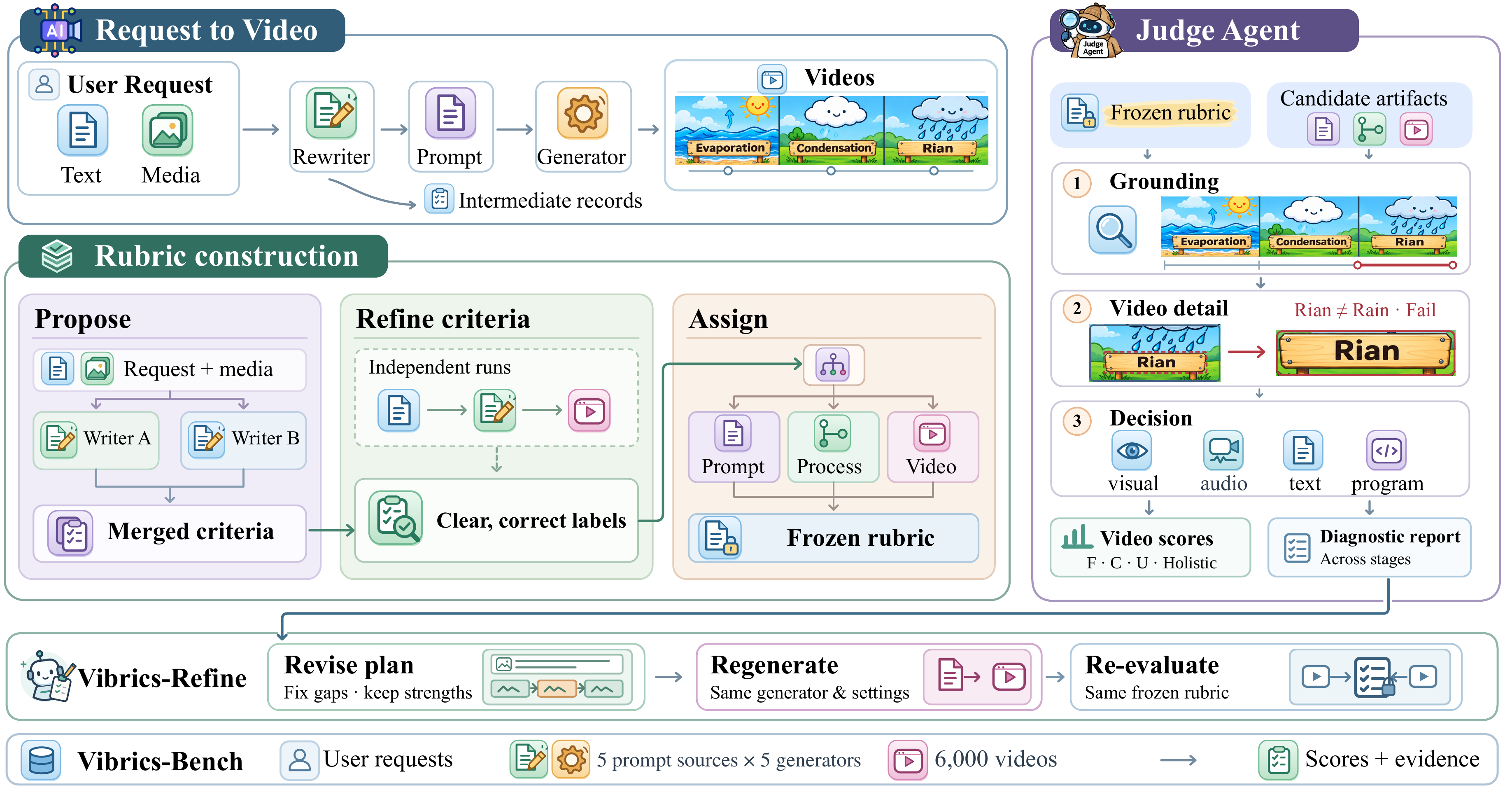}
\caption{Vibrics workflow. \textbf{Request to Video} produces a rewritten prompt, available process records, and a video. \textbf{Rubric construction} merges two writers' proposals, refines criteria using separate construction runs when available, assigns stages, and freezes the rubric. The \textbf{Judge Agent} gathers evidence and judges criteria, yielding structured and holistic scores and diagnoses (e.g., the misspelled label \emph{Rian}). \textbf{Vibrics-Refine} revises the plan, regenerates with the same generator and settings, and re-evaluates with the frozen rubric.}
\label{fig:method}

\end{figure*}

\section{Introduction}
\label{sec:intro}

Users typically describe the videos they want through open-ended requests, often accompanied by reference media, rather than prompts tailored to a particular generator. Video creation platforms such as HeyGen and InVideo increasingly automate the conversion of these requests into generation prompts and then into videos \citep{heygen2026videoagent,invideo2026filmmaking}. A visually appealing video, however, may still fail to satisfy the original request. As illustrated in Figure~\ref{fig:overview}, a rewriter may omit the requested cartoon style and English labels, whereas a generator may render ``Rain'' as ``Rian'' even when the prompt retains the labeling requirement. Pipeline evaluation thus requires assessing visual quality and request fulfillment and tracing unmet requirements across stages.

Existing video evaluators assess quality and alignment through predefined dimensions \citep{huang2024vbench,liu2024evalcrafter} or learned metrics \citep{he2024videoscore}, while recent approaches adopt task-specific rubrics \citep{zeng2026videoargus,jia2026raven}. Complete pipeline evaluation faces two challenges. First, rewriting complicates consistent evaluation across pipelines: rewriters may omit different requirements, so evaluations against rewritten prompts may miss original requirements and lack comparability. Second, final video evaluation cannot localize failures: distinguishing rewriting omissions from generation failures requires linking judgments across stages. Table~\ref{tab:compare} compares these capabilities across representative evaluators. Human preference alignment further requires understanding how attributes shape the intended viewing experience.

\begin{table}[t]
\centering
\caption{Video and pipeline evaluation capabilities. Task rubric: task-specific criteria; stage analysis: prompts and available process records. \(\checkmark\): supported; \(\times\): outside scope.}
\label{tab:compare}
\footnotesize
\setlength{\tabcolsep}{1.4pt}
\renewcommand{\arraystretch}{1.06}
\begin{tabular*}{\columnwidth}{@{\extracolsep{\fill}}lcccccc@{}}
\toprule
Method & \shortstack{Visual\\quality} & \shortstack{Input\\fidelity} & \shortstack{Task\\rubric} & \shortstack{Evidence\\report} & \shortstack{Stage\\analysis} & \shortstack{Rewrite\\comparison} \\
\midrule
VBench & $\checkmark$ & $\checkmark$ & $\times$ & $\times$ & $\times$ & $\times$ \\
VideoScore & $\checkmark$ & $\checkmark$ & $\times$ & $\times$ & $\times$ & $\times$ \\
VideoArgus & $\checkmark$ & $\checkmark$ & $\checkmark$ & $\checkmark$ & $\times$ & $\times$ \\
RAVEN-Eval & $\checkmark$ & $\checkmark$ & $\checkmark$ & $\times$ & $\times$ & $\times$ \\
\rowcolor{vibricsrow}[2.88pt][2.88pt] \vibrowedge{0pt}{2.88pt} \textbf{Vibrics} & $\checkmark$ & $\checkmark$ & $\checkmark$ & $\checkmark$ & $\checkmark$ & \vibrowedge{2.88pt}{0pt} $\checkmark$ \\
\bottomrule
\end{tabular*}
\end{table}
To address these challenges, we introduce \textbf{Vibrics}, a unified framework for pipeline evaluation and diagnosis. Vibrics merges independent rubric proposals grounded in the original request and reference media, refines acceptance conditions using separate construction runs when available, and freezes the rubric before examining candidates. All pipelines for a request share this rubric. A Judge Agent selects tools and gathers evidence of requirement preservation in rewritten prompts and realization in videos, consulting available process traces. Linking judgments for each requirement distinguishes rewriting omissions from generation failures. Video judgments yield \emph{Fulfillment} (request satisfaction), \emph{Craft} (visual quality), and their average, \emph{Utility}. Guided by our human preference analysis, the agent integrates criterion-level findings and audiovisual evidence into holistic judgments. The diagnostic report identifies failures to address and strengths to preserve.

We further introduce \textbf{Vibrics-Refine}, which translates these diagnoses into targeted revisions of structured production plans and generation prompts. Regeneration uses the same generator and settings, and both videos are evaluated against the frozen rubric. In Vibrics evaluations, our method achieves the highest Utility across all three generators and exceeds VISTA \citep{vista2025} by 6.8 points in Fulfillment and 4.1 in Utility overall. External metrics also show gains in alignment and visual consistency. Independent expert rankings give Vibrics-Refine a first-place share of 54.4\%, versus 17.1\% for VISTA.

To validate Vibrics and compare pipelines systematically, we construct \textbf{Vibrics-Bench}, crossing five prompt sources with five video generators on 240 open-ended requests covering \nbenchvideos{} videos, with expert assessments on 120 requests. Independent expert audits support the validity of the rubrics and the accuracy of criterion judgments. Vibrics agrees with experts on Fulfillment and Craft at levels comparable to inter-expert agreement. Vibrics achieves 74.7\% mean ordering accuracy on video pairs with unequal expert ratings, outperforming the evaluated automatic baselines. Rubric-guided evaluation also yields more stable scores across runs, reducing the average standard deviation from 0.48 to 0.13. Our analysis reveals that human preferences extend beyond aggregate attribute ratings. Both human and automatic evaluations show that rewriting gains depend on the generator, and that improved Fulfillment need not translate into better visual quality.

\textbf{Contributions.} (1) We introduce \textbf{Vibrics}, which uses shared, request-specific rubrics and evidence-grounded \mbox{judgments} to evaluate and diagnose video generation pipelines, with holistic evaluation informed by human aesthetic preferences. (2) We propose \textbf{Vibrics-Refine}, which uses criterion-level diagnoses to improve video generation across rewriting methods and generators, with gains supported by automatic metrics and expert rankings. (3) We construct \textbf{Vibrics-Bench}, a crossed benchmark covering 6,000 videos, to validate Vibrics, examine human preferences, and characterize the roles of rewriting and generation in request fulfillment and visual quality.

\section{Vibrics: Evaluate, Diagnose, Refine}
\label{sec:method}

Let \(x\) denote the original user request, including any reference media. A rewriter \(\pi\) produces a generation prompt \(p=\pi(x)\) and may expose intermediate process traces. A generator \(g\) then produces a video \(v_{\pi,g}=g(p)\). As shown in Figure~\ref{fig:method}, Vibrics first constructs a rubric from \(x\) and freezes it before examining candidates for scoring (Section~\ref{sec:rubric}). A Judge Agent gathers evidence to evaluate criteria at the relevant stages (Section~\ref{sec:execute}). Video judgments yield Fulfillment, Craft, and Utility and inform holistic evaluation (Section~\ref{sec:score}), while cross-stage judgments guide diagnosis and refinement (Section~\ref{sec:refine}).

\subsection{Request-Specific Rubric Construction}
\label{sec:rubric}

Vibrics builds a rubric from the original request and reference media. The rubric contains individual criteria for assessing user requirements and visual quality. Each criterion specifies an acceptance condition or scoring anchors and the evidence needed for judgment. Construction \mbox{proceeds} in three stages: \emph{Rubric Proposal}, \emph{Rubric Refinement}, and \emph{Stage Assignment} (Appendix~\ref{app:prompts-construction}).

\paragraph{Rubric Proposal.}
Two vision-language models independently analyze the original inputs from complementary perspectives, decomposing the request into atomic requirements grounded in explicit instructions, directly implied requirements, and facts from reference media. An atomic requirement can be assessed independently and cannot be split further without losing meaning or introducing redundant judgments. For example, a request for a screen to light up and display a product animation contains two independently assessable requirements. Screen activation itself must be assessed as a transition: observing darkness and illumination without their temporal relation does not establish that the transition occurred. Each model proposes criteria with acceptance conditions, sources in the original inputs, and evidence requirements. A fusion model merges overlapping criteria, resolves differences in interpretation, and retains distinct requirements supported by the original inputs.

\paragraph{Rubric Refinement.}
Vibrics reviews the merged criteria to recover omitted requirements, remove duplicates, verify reference facts, and clarify acceptance conditions. When available, separate construction runs provide example prompts and videos without using the candidates to be scored. These examples help distinguish valid realizations from plausible failures, but every request-specific criterion must remain supported by the original inputs. Vibrics formulates challenge questions to guide evidence collection without adding scoring votes. For screen activation, a challenge question asks whether the screen remains illuminated without showing the requested transition (Table~\ref{tab:rubric-example}). The review also checks that criteria can be assessed using observable evidence and adds applicable visual quality criteria and programmatic checks for measurable delivery specifications.

\paragraph{Stage Assignment.}
Vibrics links each requirement to the relevant pipeline stages through stage-specific criteria. Prompt criteria assess requirement preservation, process criteria examine available execution records, and video criteria assess requirement realization. Criteria for the same requirement use stage-specific acceptance conditions and evidence. Applicable request-specific video criteria contribute to Fulfillment, visual quality criteria to Craft, and prompt and process judgments support diagnosis. For each request, all pipelines share the same rubric, frozen before examining candidates for scoring.

\subsection{Evidence-Grounded Evaluation}
\label{sec:execute}

Given the frozen rubric and candidate outputs, the Judge Agent evaluates each criterion without modifying the rubric. Criterion-level evaluation proceeds in two steps: evidence grounding and criterion judgment. This separation enables targeted evidence collection for individual criteria.

\paragraph{Evidence Grounding.}
The Judge Agent locates relevant evidence at the assigned pipeline stage. For prompt and process criteria, it examines passages in the rewritten prompt and available execution records. For video criteria, it first examines a temporal overview and inspects relevant intervals in greater detail when needed \citep{chen2025reliablejudge,chen2024mllmjudge,evaluationagent2024}. For temporal requirements, the evidence must capture the relevant states and their temporal relations. The agent can also inspect audio tracks and compare generated content with reference media. It checks text and numerical facts against their sources and retrieves measured video properties for delivery specifications. Appendix~\ref{app:rubric-schema} details the evidence requirements.

\paragraph{Criterion Judgment.}
The agent selects an evaluator matched to the criterion and its evidence: text models for prompts and process records, vision-language models for visual content and temporal events, audio-capable multimodal models for sound and audiovisual relationships, and programmatic checks for measurable specifications. Each judgment follows the acceptance condition or scoring anchors in the frozen rubric. Challenge questions help expose plausible failures, while ambiguous or conflicting observations trigger further evidence collection. The agent records judgments, evidence, and reasoning, distinguishing insufficient evidence from observed violations. These records support scoring and diagnosis.

\subsection{Structured and Holistic Evaluation}
\label{sec:score}

Vibrics reports three structured video scores: Fulfillment (\(F\)), Craft (\(C\)), and their combined Utility (\(U\)), complemented by holistic evaluation. Prompt and process judgments support diagnosis and do not enter these scores.

\paragraph{Fulfillment.}
Let \(\mathcal{L}_T(x)\) denote the set of distinct, applicable video criteria derived from request \(x\), and \(s_\ell\in[0,1]\) the score of criterion \(\ell\). Fulfillment weights these criteria equally, including semantic judgments and programmatic checks. Missing required elements count as failures, not as inapplicable criteria. Challenge questions guide evidence collection without adding scores.

\paragraph{Craft.}
Craft groups visual quality aspects, such as rendering, composition, motion, and consistency, into dimensions (Table~\ref{tab:app-craft-dimensions}). Let \(\mathcal{F}\) denote the applicable dimensions, \(D_f\) the applicable aspects of dimension \(f\), and \(s_d\in[0,1]\) the normalized aspect score. Scores use graded 0--10 anchors before normalization: for composition, 0 indicates severe subject presentation failures, 6 clear subjects with local layout issues, and 10 composition that consistently serves the content. Averaging within and then across dimensions gives each dimension equal weight. We compute:
\begin{equation}
\begin{aligned}
F &= \frac{1}{|\mathcal{L}_T(x)|}\sum_{\ell\in\mathcal{L}_T(x)}s_\ell,\\[3pt]
C &= \frac{1}{|\mathcal{F}|}\sum_{f\in\mathcal{F}}\frac{1}{|D_f|}\sum_{d\in D_f}s_d.
\end{aligned}
\label{eq:fc}
\end{equation}

\paragraph{Utility.}
Utility combines the scores as \(U=0.5F+0.5C\), giving equal weight to request satisfaction and visual quality. Scores lie in \([0,1]\) and are reported on a 0--100 scale in pipeline comparisons. Reporting \(F\) and \(C\) alongside \(U\) separates fulfillment gains from changes in visual quality.

\paragraph{Holistic Evaluation.}
Our analysis of human preferences (Section~\ref{sec:human-preference}) shows that identical Fulfillment and Craft ratings can correspond to distinct overall preferences. Drawing on expert judgments, we design evaluation instructions that guide the agent to interpret individual attributes in their creative context. The agent first interprets the original request, reference media, and shared rubric to establish the intended viewing experience. It then integrates criterion-level findings with audiovisual evidence, reasoning about how narrative, composition, motion, rhythm, and sound interact over time. This assessment considers both expressive strengths and the consequences of individual defects for the overall experience. Finally, the agent compares candidates within requests, revisits key evidence, and resolves disagreements to obtain holistic scores and rankings (Appendix~\ref{app:holistic-implementation}).

\subsection{Pipeline Diagnosis and Refinement}
\label{sec:refine}

\paragraph{Pipeline Diagnosis.}
Vibrics links judgments and evidence for the same requirement across stages. Requirements omitted or weakened during rewriting suggest restoring or clarifying instructions; those retained in the prompt but unrealized in the video suggest revising their description or temporal arrangement. The diagnostic report records these failures alongside fulfilled requirements and strengths in visual quality, guiding what to revise and preserve.

\paragraph{Diagnosis-Guided Refinement.}
\mbox{\textbf{Vibrics-Refine}} turns these diagnoses into a revised production plan and prompt. Given the original request and reference media, initial prompt and video, and diagnostic report, a Refiner determines which elements to revise or retain, considering dependencies among requirements and the constraints of the target generator. It can inspect video segments, audio, reference media, and available process traces for additional evidence. The revised plan comprises a global description of the scene, subjects, and visual style, and temporal events specifying actions, shots, and audio. This structure coordinates related requirements within the available duration. Vibrics-Refine converts the plan into a prompt for the target generator while preserving explicit instructions and facts from reference media (Appendix~\ref{app:refiner-implementation}).

\begin{table*}[t]
\centering
\caption{Agreement with expert overall ratings. Correlations are multiplied by 100; ordering accuracy is in percent. Expert A and B report agreement with each expert separately. Bold and underline indicate the best and second-best automatic results.}
\label{tab:alignment}
\small
\setlength{\tabcolsep}{4pt}
\renewcommand{\arraystretch}{1.05}
\resizebox{.92\textwidth}{!}{%
\begin{tabularx}{\textwidth}{@{}l*{6}{>{\raggedleft\arraybackslash}X}@{}}
\toprule
 & \multicolumn{3}{c}{Mean correlation $\uparrow$} & \multicolumn{3}{c}{Ordering accuracy $\uparrow$} \\
\cmidrule(lr){2-4}\cmidrule(lr){5-7}
Evaluator & Kendall & Spearman & Pearson & Expert A & Expert B & Avg. \\
\midrule
CLIPScore & 8.46 & 11.91 & 12.75 & 53.92 & 55.16 & 54.54 \\
VQAScore & -1.56 & -1.89 & -3.40 & 49.23 & 48.99 & 49.11 \\
VideoScore & -16.37 & -21.96 & -26.42 & 42.73 & 39.53 & 41.13 \\
VBench Quality & 0.40 & 0.20 & -1.10 & 49.71 & 50.73 & 50.22 \\
VBench Semantic & 4.37 & 5.93 & 5.82 & 52.04 & 52.59 & 52.32 \\
VBench Temporal & 4.54 & 5.81 & 7.37 & 52.60 & 52.30 & 52.45 \\
VBench Aesthetic & 1.66 & 1.86 & 1.40 & 50.72 & 50.85 & 50.79 \\
Holistic VLM & 42.65 & 50.48 & 55.37 & 52.66 & 54.88 & 53.77 \\
VideoArgus & 41.49 & 52.49 & 57.43 & 65.41 & 67.45 & 66.43 \\
\rowcolor{vibricsrow} Vibrics (Utility) & \underline{45.02} & \underline{57.44} & \textbf{63.65} & \underline{72.41} & \underline{75.56} & \underline{73.99} \\
\rowcolor{vibricsrow} Vibrics (Holistic) & \textbf{45.89} & \textbf{58.53} & \underline{60.24} & \textbf{73.16} & \textbf{76.19} & \textbf{74.68} \\
Human--human & 54.24 & 65.42 & 69.35 & 66.85 & 74.28 & 70.57 \\
\bottomrule
\end{tabularx}%
}
\end{table*}

\paragraph{Regeneration and Re-evaluation.}
The revised prompt \(p'\) is submitted to the same generator under the original settings to obtain \(v'=g(p')\). Vibrics evaluates the initial and refined videos against the same frozen rubric, keeping the evaluation criteria fixed throughout the comparison. Comparing criterion-level judgments shows which previously unmet requirements are now fulfilled, which remain unmet, and whether previously fulfilled requirements are preserved. Changes in Fulfillment, Craft, and Utility summarize the effect of refinement on the generated video.

\section{Vibrics-Bench: Pipeline Evaluation}
\label{sec:benchmark}

We construct \textbf{Vibrics-Bench} to study complete video generation pipelines, from open-ended user requests to generated videos. It supports validation of Vibrics against independent expert judgments and systematic comparisons of rewriting methods and generators under shared evaluation criteria.

\subsection{User Requests and Reference Media}

Vibrics-Bench comprises 240 requests spanning eight input types and diverse production scenarios, including advertising, education, short drama, corporate communication, and healthcare. The requests describe production goals rather than prescribing model-ready prompts, leaving rewriting to the pipeline. They cover video generation, editing, compositing, and effect enhancement. Inputs range from text-only descriptions to requests with documents, images, audio, and source videos. Documents supply facts, images establish identity, and source videos supply editing content.

Human reviewers verify that each request is feasible and that its reference materials are accessible. They make measurable delivery requirements explicit, including duration, aspect ratio, and resolution, so these can be verified programmatically. All requests are finalized before rubric construction and video generation. Appendix~\ref{app:configuration} details the composition of the requests and reference materials.

\subsection{Crossed Pipeline Design}

We compare five prompt sources: Direct uses the original request unchanged; Structured Skill follows predefined rewriting instructions; SCMAPR \citep{scmapr2026} uses multi-agent refinement; VPO \citep{cheng2025vpo} applies a learned prompt optimizer; and APE combines structured planning, conditional retrieval of reference materials, and review. For each request, every resulting prompt is passed to all five generators: Wan~2.7 \citep{wang2025wan}, HappyHorse, LTX~2.5, MiniMax-H3, and Seedance \citep{gao2025seedance}. The full \(5\times5\) design comprises 25 pipelines per request and \nbenchvideos{} videos.

Holding the generator fixed compares rewriting methods through the videos they produce, while holding the generation prompt fixed compares generators on the same input. All 25 pipelines for a request share one frozen rubric, ensuring that both comparisons use the same evaluation criteria. We retain prompts, available process traces, videos, and criterion judgments with supporting evidence for quantitative evaluation and diagnosis (Appendix~\ref{app:config}).

\begin{figure*}[t]
\centering
\includegraphics[width=\textwidth]{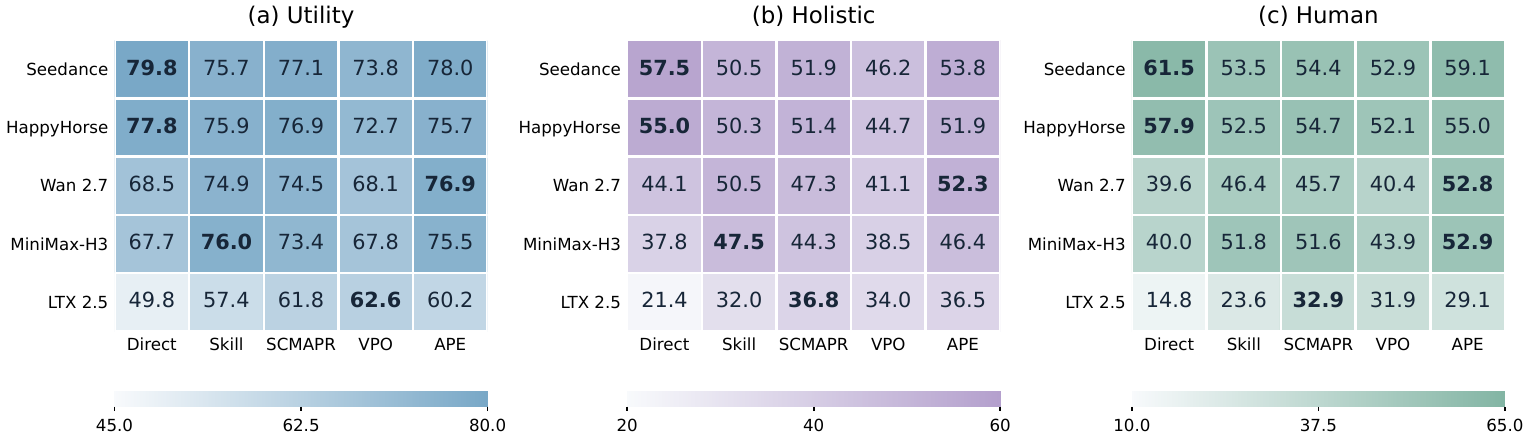}
\caption{Mean Utility, holistic scores, and expert ratings on 120 requests. Panels use separate color scales; Skill denotes Structured Skill.}
\label{fig:fcu-matrix}
\end{figure*}

\subsection{Human Evaluation and Expert Audits}
\label{sec:benchmark-annotations}

We conduct independent expert assessments of rubric construction, criterion judgments, video scores, and diagnostic reports. In the rubric and criterion audit, experts first check whether each criterion is supported by the original request and reference media. They then judge the corresponding criterion instance without seeing the Judge Agent's decision. A separate audit assesses judgment accuracy at all stages.

For video evaluation, two experts independently assess videos across 120 requests. Videos are presented in randomized order with pipeline identities hidden. With access to the original requests and reference media, experts assign ratings from 0 to 10 for request fulfillment, visual quality, and overall satisfaction. The overall rating is elicited directly rather than derived from the other two ratings, providing an independent reference for both Utility and holistic evaluation. Experts also assess whether each diagnostic report identifies the video's most important problem. Appendices~\ref{app:annotation-protocol} and~\ref{app:items} detail these assessments.

For Vibrics-Refine, two experts independently rank five regenerated candidates in each of 120 comparison sets. This separate preference study assesses refinement independently of Vibrics scores (Section~\ref{sec:exp-refine} and Appendix~\ref{app:refine-protocol}).

\section{Experiments and Analysis}
\label{sec:experiments}

We validate Vibrics against expert assessments, examine rubric-guided evaluation, study human preferences, and analyze how rewriting and generation affect pipeline performance. Finally, we evaluate diagnosis-guided refinement.

\subsection{Experimental Setup}
\label{sec:exp-setup}

\begin{table}[!t]
\centering
\caption{Mean pairwise win rates (\%) on 120 human-annotated requests. Bold and underline denote first and second place within each group and column.}
\label{tab:ranking-winrate}
\small
\setlength{\tabcolsep}{4pt}
\renewcommand{\arraystretch}{1.02}
\begin{tabular*}{\columnwidth}{@{\extracolsep{\fill}}lrrr@{}}
\toprule
Method & Utility & Holistic & Human \\
\midrule
\multicolumn{4}{@{}l}{\textit{Prompt rewriters}} \\
APE & \textbf{65.83} & \textbf{66.56} & \textbf{69.79} \\
Structured Skill & 54.27 & 56.56 & 46.04 \\
SCMAPR & \underline{62.92} & \underline{59.90} & \underline{58.33} \\
VPO & 37.92 & 30.21 & 43.12 \\
Direct & 29.06 & 36.77 & 32.71 \\
\midrule
\multicolumn{4}{@{}l}{\textit{Video generators}} \\
Seedance & \textbf{78.24} & \underline{74.12} & \textbf{83.24} \\
HappyHorse & \underline{73.76} & \textbf{75.89} & \underline{76.46} \\
MiniMax-H3 & 45.50 & 34.65 & 50.43 \\
Wan~2.7 & 50.42 & 60.64 & 37.60 \\
LTX~2.5 & 2.08 & 4.69 & 2.27 \\
\bottomrule
\end{tabular*}
\end{table}

\paragraph{Evaluation baselines.} We compare Utility and holistic evaluation with CLIPScore, VQAScore, VideoScore, VBench metrics, Holistic VLM, and VideoArgus. Expert overall ratings serve as the reference. Controlled experiments compare evaluation methods on matched videos using the same evaluator backbone. Implementation details and model configurations are provided in Appendix~\ref{app:model-selection}.

\paragraph{Evaluation metrics.} We measure human alignment using Kendall's \(\tau_b\), Spearman's \(\rho\), Pearson's \(r\), and ordering accuracy. Ordering accuracy measures the fraction of video pairs with unequal expert ratings that an evaluator orders correctly; tied predictions count as incorrect. Correlations and ordering accuracies are computed within each request and averaged across experts and requests. We also report ordering accuracy for each expert separately. Pipeline comparisons report structured scores, holistic scores, and expert ratings, along with mean pairwise win rates.

\subsection{Expert Validation and Human Alignment}
\label{sec:exp-validation}

\paragraph{Rubric validity and judgment accuracy.} Both experts find that over 97\% of the reviewed criteria are supported by the original requests and reference media. Vibrics agrees with expert consensus on 85.3\% of comparable criterion judgments, with a macro F1 score of 0.76. A separate audit finds agreement of approximately 80\% or higher at each of the prompt, process, and video stages. Experts also judge 89.6\% of the diagnostic reports to identify the most important problem in the generated video (Appendix~\ref{app:items}).

\paragraph{Human alignment.} Fulfillment and Craft reach Kendall correlations of 0.460 and 0.314 with experts, versus inter-expert correlations of 0.499 and 0.384. Utility and holistic evaluation reach 0.450 and 0.459, versus \mbox{0.542 between experts (Table~\ref{tab:reliability-5gen}).}

\paragraph{Comparison with existing evaluators.} Vibrics outperforms the evaluated automatic baselines across all four metrics (Table~\ref{tab:alignment}). Utility and holistic evaluation achieve ordering accuracies of 74.0\% and 74.7\%, exceeding VideoArgus by 7.6 and 8.2 percentage points, respectively. Holistic evaluation improves ordering accuracy against both experts.

\begin{figure}[t]
\centering
\includegraphics[width=.86\columnwidth]{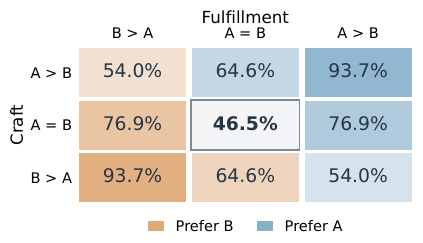}
\caption{Preferences for same-request video pairs. Colored cells show the share preferring A or B, including ties in the denominator; the center shows distinct overall ratings given identical F and C.}
\label{fig:human-preference}
\end{figure}

\subsection{Effects of Rubric-Guided Evaluation}
\label{sec:exp-rubric-guidance}

\paragraph{Rubric guidance and score aggregation.} In a matched comparison, Codex performs free-form evaluation, Codex + Vibrics uses the rubric and evidence to produce an overall score, whereas criterion aggregation computes a structured score. Relative to Codex, ordering accuracy improves by 10.4--10.9 and 8.0--12.9 percentage points, respectively (Table~\ref{tab:agent-complete}). Codex + Vibrics also improves visual quality ordering by 7.0--10.1 points (Table~\ref{tab:craft-alignment}). Neither rubric-based approach consistently leads in overall ordering accuracy. Explicit criteria and evidence thus benefit evaluation even without aggregation, while aggregation provides component scores and judgments for diagnosis.

\paragraph{Evaluation stability and robustness.} Over three runs per video (0--10 scale), criterion aggregation reduces mean score standard deviation from 0.48 to 0.13 compared with Codex. With the rubric fixed, replacing the Judge model yields 72.8\% ordering accuracy versus 73.5\% originally. Replacing both yields 70.9\%, with audio evaluation and programmatic checks fixed (Table~\ref{tab:component-robustness}).

\paragraph{Efficiency and rubric reuse.} Rubrics are constructed once per request and reused across pipelines, with concurrent criterion evaluation. Criterion-level evaluation averages 8.6 minutes per video, excluding generation. Adding a generator reuses prompts and rubrics; adding a rewriter requires new prompts but reuses rubrics. Existing judgments remain reusable under unchanged inputs and settings.

\begin{table*}[t]
\centering
\caption{Refinement results. Two experts independently rank five regenerated videos per set (120 sets; initial videos excluded); Top-1 is the first-place share (\%), splitting ties. Vibrics uses matched sets (Appendix~\ref{app:refine-protocol}), external metrics all sets. Vibrics and VBench use 0--100 scores. Sub./Bg./Img.: subject/background consistency and imaging quality; Align./Visual/Phys.: VideoScore2 alignment, visual quality, and physical consistency. Remaining metrics: Table~\ref{tab:refine-external-full}. Best and second-best: bold and underline.}
\label{tab:refinement}
\small
\setlength{\tabcolsep}{2.2pt}
\renewcommand{\arraystretch}{1.10}
\resizebox{.92\textwidth}{!}{%
\begin{tabular*}{\textwidth}{@{\extracolsep{\fill}}lrrrrrrrrrrr@{}}
\toprule
 & \multicolumn{2}{c}{Human} & \multicolumn{3}{c}{Vibrics} & \multicolumn{3}{c}{VBench} & \multicolumn{3}{c}{VideoScore2} \\
\cmidrule(lr){2-3}\cmidrule(lr){4-6}\cmidrule(lr){7-9}\cmidrule(lr){10-12}
Method & Mean rank $\downarrow$ & Top-1 $\uparrow$ & $F\uparrow$ & $C\uparrow$ & $U\uparrow$ & Sub. $\uparrow$ & Bg. $\uparrow$ & Img. $\uparrow$ & Align. $\uparrow$ & Visual $\uparrow$ & Phys. $\uparrow$ \\
\midrule
Initial & -- & -- & 70.47 & 63.28 & 66.88 & \underline{81.75} & 88.74 & \textbf{66.50} & 3.77 & \underline{4.18} & 3.85 \\
Resample & 3.78 & 4.17 & 70.43 & 63.16 & 66.80 & \underline{81.75} & 88.57 & \underline{66.11} & 3.76 & 4.13 & 3.87 \\
Free-form & 3.28 & 12.29 & 76.61 & 64.05 & 70.33 & 80.55 & 88.11 & 64.51 & \underline{4.00} & \textbf{4.21} & \textbf{4.01} \\
VQQA & 2.96 & 12.08 & 77.27 & 65.14 & 71.20 & 80.98 & 88.20 & 65.20 & 3.89 & 4.09 & \underline{3.95} \\
VISTA & \underline{2.88} & \underline{17.08} & \underline{78.39} & \underline{66.68} & \underline{72.54} & 81.63 & \underline{88.77} & 64.78 & 3.90 & 4.14 & 3.94 \\
\rowcolor{vibricsrow}[6.53pt][6.53pt] \vibrowedge{0pt}{6.53pt} \textbf{Vibrics-Refine} & \textbf{2.09} & \textbf{54.38} & \textbf{85.15} & \textbf{68.08} & \textbf{76.61} & \textbf{82.73} & \textbf{89.10} & 66.07 & \textbf{4.02} & 4.16 & \vibrowedge{6.53pt}{0pt} 3.90 \\
\bottomrule
\end{tabular*}%
}
\end{table*}

\subsection{Understanding Human Preferences}
\label{sec:human-preference}

\paragraph{Human preference patterns.} We analyze how fulfillment and craft relate to overall human preferences across 120 requests. For each expert, we compare pairs of videos generated for the same request and group them by their relative fulfillment and craft ratings (Figure~\ref{fig:human-preference}). When both dimensions favor the same video, the expert's overall preference follows their shared direction in 93.7\% of comparisons. When they disagree, experts favor higher fulfillment in 54.0\% of comparisons and higher craft in 28.1\%. Notably, even when two videos receive identical fulfillment and craft ratings, experts express distinct overall preferences in 46.5\% of comparisons. These findings motivate holistic evaluation that interprets fine-grained attributes and their interactions in the context of the intended viewing experience.

\paragraph{Holistic preference alignment.} Holistic evaluation improves ordering agreement with both experts (Table~\ref{tab:alignment}), with larger gains on comparisons involving competing strengths. When human fulfillment and craft ratings favor different videos, ordering accuracy increases from 65.6\% to 68.3\%. Among pairs with strong expert consensus generated by the same generator, accuracy improves from 76.7\% to 79.8\%. These results highlight the benefit of holistic reasoning for fine-grained preference judgments, complementing the interpretability and diagnostic value of structured evaluation.

\begin{figure}[!t]
\centering
\includegraphics[width=\columnwidth]{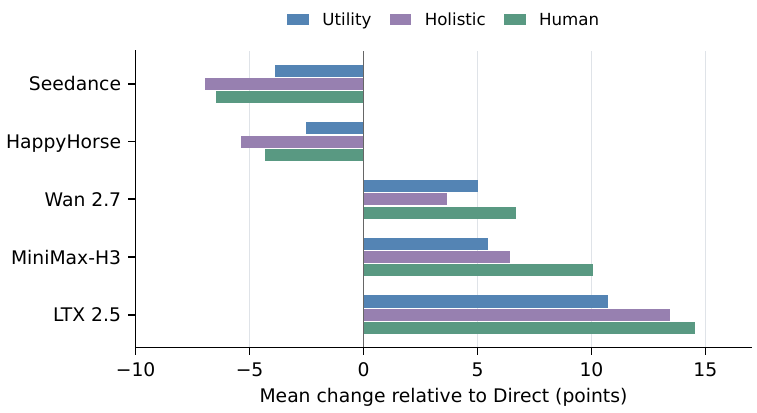}
\caption{Mean paired score changes relative to Direct across four rewriters on the human-annotated requests.}
\label{fig:rewriting-effects}
\end{figure}

\subsection{Pipeline Performance and Diagnosis}
\label{sec:exp-main}
\label{sec:exp-findings}

\paragraph{Agreement with expert rankings.} Utility, holistic evaluation, and expert ratings all identify APE as the strongest prompt source, with mean pairwise win rates of 65.8\%, 66.6\%, and 69.8\%, respectively (Table~\ref{tab:ranking-winrate}). APE retains its lead under both automatic evaluations on the \mbox{full benchmark, supporting system-level comparisons.}

\paragraph{Generator-dependent rewriting.} Across four rewriters, all three evaluations show negative mean gains relative to Direct for Seedance and HappyHorse and positive gains for the other three generators (Figures~\ref{fig:fcu-matrix} and~\ref{fig:rewriting-effects}). Expert-rated gains range from $-6.5$ points for Seedance to $+14.6$ for LTX~2.5. Both automatic evaluations match expert change directions in 19 of 20 rewriter--generator comparisons. The full benchmark confirms what global rankings obscure.

\paragraph{Fulfillment and visual quality.} Across the 20 comparisons with Direct, the average absolute change in Fulfillment exceeds that in Craft (8.4 vs. 3.1 points under Vibrics; 9.4 vs. 3.5 under expert evaluation). Both evaluations indicate that rewriting affects request fulfillment more strongly than visual quality. Separate scores are thus essential for comparing rewriters (Appendix~\ref{app:ranking}).

\paragraph{Pipeline diagnosis.} All four rewriters have higher measured prompt-stage absence rates than Direct (3.1--17.7\% vs. 1.0\%; Figure~\ref{fig:prompt-absence}). Even preserved requirements can remain unrealized, as illustrated by missing accompaniment in a sleeve dance video and missing brand information in an automotive advertisement. Cross-stage judgments distinguish these failures and guide targeted refinement (Appendix~\ref{app:report-cases}).

\subsection{Diagnosis-Guided Video Refinement}
\label{sec:exp-refine}

\paragraph{Experimental protocol.} We use 300 initial videos spanning 20 requests, five prompt sources, and three generators. Resample retains the prompt; Free-form revises it using the request and initial prompt; VQQA \citep{vqqa2026} uses visual question answering; and VISTA \citep{vista2025} incorporates visual, audio, and contextual feedback. All methods generate one candidate per initial video with the same generator, settings, and seed. Evaluation uses Vibrics, VBench, VideoScore2 \citep{he2025videoscore2}, \mbox{and expert rankings (Appendix~\ref{app:refine-protocol}).}

\paragraph{Expert preferences.} Both experts assign Vibrics-Refine a first-place share exceeding 50\%. Its mean rank and first-place share are 2.09 and 54.4\%, versus 2.88 and 17.1\% for VISTA (Table~\ref{tab:refinement}). Pairwise win rates reach at least 70\% against every baseline (Appendix~\ref{app:refine-analysis}), establishing an advantage independent of Vibrics scores.

\paragraph{Automatic evaluation.} Resampling barely changes Utility (66.9 to 66.8), whereas all prompt refinement methods improve it. Vibrics-Refine leads in Fulfillment, Craft, and Utility, surpassing VISTA by 6.8 points in Fulfillment and 4.1 in Utility (Table~\ref{tab:refinement}). It also leads in VideoScore2 alignment (4.02 vs. 3.90 for VISTA) and VBench subject and background consistency (Table~\ref{tab:refinement}), while some quality measures favor other methods (Table~\ref{tab:refine-external-full}).

\paragraph{Consistency across pipelines.} Vibrics-Refine leads in all three generator groups, exceeding the best baseline in each by 2.5--5.0 Utility points (Table~\ref{tab:refine-group-utility}). Across generators, Fulfillment improves over the initial videos by 12.5--17.5 points and Craft by 3.2--6.0 (Table~\ref{tab:refine-generator-fc}). Even prompts optimized by APE benefit from refinement. Feedback on generated videos thus complements initial prompt optimization.

\paragraph{Diagnostic examples.} In the product launch example, Vibrics-Refine restores screen activation and the spoken slogan, though the illuminated display affects the minimalist composition. In the sports advertisement, a dedicated finish-line interval restores the missing crossing event, but the requested freeze frame remains absent (Appendix~\ref{app:sports-refinement}). These cases show targeted revisions and how the shared rubric identifies repaired and remaining failures.

\section{Related Work}
\label{sec:related}

\paragraph{Video generation evaluation.}
\textls[-10]{VBench \citep{huang2024vbench}, VBench++ \citep{huang2024vbenchpp}, VBench-2.0 \citep{zheng2025vbench2}, and EvalCrafter \citep{liu2024evalcrafter} assess video quality across dimensions. T2V-CompBench \citep{sun2024t2vcompbench}, AIGCBench \citep{fan2024aigcbench}, and VideoPhy \citep{bansal2024videophy} target compositional generation, image-conditioned generation, and physical plausibility, respectively. VQAScore and T2VScore estimate semantic alignment or video quality (\citealp{lin2024vqascore,wu2024t2vscore}; cf.\ \citealp{gao2025generativeghost}). VideoScore, VideoScore2, and VideoReward learn evaluators or reward models from human feedback \citep{he2024videoscore,he2025videoscore2,liu2025videoreward}. Video-Bench \citep{han2025videobench} improves human alignment through multimodal reasoning. PEBench \citep{shao2026pebench} validates prompt enhancer scores against video ratings. Vibrics studies how fine-grained judgments relate to human preferences to guide holistic evaluation, retaining criterion-level evidence for diagnosis. Vibrics-Bench crosses prompt sources and generators under shared rubrics from \mbox{original requests for systematic pipeline comparisons.}}\looseness=-1\relax\par

\paragraph{Rubric-guided evaluation.}
TIFA \citep{hu2023tifa}, DSG \citep{cho2024dsg}, FActScore \citep{min2023factscore}, and CheckEval \citep{lee2024checkeval} decompose complex evaluation tasks into individual checks. Model-based evaluation \citep{zheng2023mtbench,chen2024mllmjudge,evaluationagent2024} and multimodal reasoning \citep{gao2026divagrpo} inform automated assessment. For videos, VideoArgus \citep{zeng2026videoargus} constructs rubrics before observing candidate outputs and gathers evidence for criterion judgments, while RAVEN-Eval \citep{jia2026raven} uses task-specific rubrics for pairwise preferences. DirectorBench \citep{chen2026directorbench} localizes bottlenecks in long-form video workflows through checkpoint evaluation tailored to user profiles. Vibrics links judgments of each user requirement across prompts, process traces, and videos to distinguish failures during rewriting from those during generation.\looseness=-1\relax\par

\paragraph{Prompt optimization for video generation.}
\textls[-10]{RAPO \citep{gao2025rapo}, VPO \citep{cheng2025vpo}, and SCMAPR \citep{scmapr2026} use retrieval, learned optimization, and multi-agent refinement, respectively. Video feedback further guides prompt revision: VISTA \citep{vista2025} combines visual, audio, and contextual critiques, VQQA \citep{vqqa2026} uses visual questions, and RAPO++ \citep{gao2025rapopp} iteratively refines prompts with multiple feedback sources. Vibrics-Refine uses criterion-level diagnoses to revise production plans, targeting unmet requirements while aiming to retain successful elements \citep[cf.][]{gao2026selfevoskill}. The frozen rubric assesses changes in fulfillment and visual quality.}\looseness=-1\relax\par

\section{Conclusion}
\label{sec:conclusion}

We introduced Vibrics, a framework for evaluating and diagnosing video generation pipelines using shared rubrics derived from original requests. Expert assessments validate the rubrics and criterion judgments, while structured and holistic evaluation align with human preferences. Vibrics-Bench reveals that human preferences extend beyond aggregate ratings and that rewriting gains depend on the generator, with larger changes in fulfillment than in visual quality. Vibrics-Refine translates criterion-level diagnoses into targeted revisions, improving Utility across all evaluated generators, with independent expert rankings supporting its effectiveness. These findings demonstrate the value of evaluating complete pipelines against original requests to understand and improve their performance.

\clearpage
\section*{AI Use Statement}

We used generative AI tools to assist with language polishing and code development. They helped improve manuscript clarity, grammar, and readability and assisted in writing and debugging research code. The authors reviewed the AI-assisted text and code and take full responsibility for the scientific content of this paper.

\section*{Impact Statement}

Vibrics aims to advance the evaluation and refinement of video generation pipelines by improving evaluation reliability, alignment with human preferences, and the interpretability of generation failures. These capabilities may support more effective and responsible video creation amid broader concerns about AI-generated content. Automated evaluations, however, may not fully reflect diverse aesthetic preferences and should complement rather than replace human judgment in subjective creative tasks.

Two compensated experts independently conducted human assessments with informed consent. Pipeline identities were hidden during video evaluation, and human evaluation records are anonymized (Appendix~\ref{app:annotation-protocol}). The videos presented and evaluated in this paper are model-generated and used solely for research and evaluation in this study, not for real-world deployment. The reported results characterize system performance within the scope of Vibrics-Bench.

\bibliography{references}
\bibliographystyle{plainnat}

\appendix
\clearpage
\onecolumn
\setlength{\intextsep}{7pt plus 2pt minus 1pt}
\setlength{\textfloatsep}{8pt plus 2pt minus 2pt}
\setlength{\floatsep}{7pt plus 2pt minus 1pt}
\begin{center}
{\Large\bfseries Appendix Contents}
\end{center}
\vspace{1.1em}
\begingroup
\setlength{\parindent}{0pt}
\setlength{\parskip}{0pt}
\newcommand{\appcontentssection}[1]{%
  \par\addvspace{10pt}%
  \noindent{\fontsize{12}{16}\selectfont\bfseries
  \hyperref[#1]{\makebox[2.5em][l]{\ref*{#1}.}\nameref*{#1}}\nobreak\dotfill\hyperref[#1]{\pageref*{#1}}\par}%
  \vspace{3pt}%
}
\newcommand{\appcontentssubsection}[1]{%
  \noindent\hspace*{1.5em}{\fontsize{11}{17}\selectfont
  \hyperref[#1]{\makebox[2.6em][l]{\ref*{#1}}\nameref*{#1}}\nobreak\dotfill\hyperref[#1]{\pageref*{#1}}\par}%
}
\appcontentssection{app:rubric}
\appcontentssubsection{app:model-selection}
\appcontentssubsection{app:rubric-schema}
\appcontentssubsection{app:holistic-implementation}
\appcontentssubsection{app:refiner-implementation}
\appcontentssection{app:configuration}
\appcontentssubsection{app:dataset-composition}
\appcontentssubsection{app:config}
\appcontentssubsection{app:annotation-protocol}
\appcontentssection{app:validation}
\appcontentssubsection{app:items}
\appcontentssubsection{app:agent-evaluation}
\appcontentssubsection{app:component-robustness}
\appcontentssubsection{app:holistic-results}
\appcontentssection{app:matrix}
\appcontentssubsection{app:ranking}
\appcontentssubsection{app:component-analysis}
\appcontentssection{app:refine-results}
\appcontentssubsection{app:refine-protocol}
\appcontentssubsection{app:refine-analysis}
\appcontentssection{app:report-cases}
\appcontentssubsection{app:case-c01}
\appcontentssubsection{app:sports-refinement}
\endgroup
\clearpage
\section{Implementation Details}
\label{app:rubric}
\subsection{Model Configuration}
\label{app:model-selection}
Table~\ref{tab:current-model-config} lists the models used for evaluation and refinement. Holistic judgment uses DeepSeek-V4.1-Flash with Qwen3.8-Omni-Flash for audiovisual observations; the hybrid configuration additionally uses Qwen4-Max for evidence verification. Qwen3.8-Omni-Flash also assists rubric construction and review for audio references. Delivery specifications are checked programmatically.

\begin{table}[H]
\centering\small
\caption{Model configuration for benchmark evaluation and prompt refinement.}
\label{tab:current-model-config}
\begin{tabular}{@{}ll@{}}
\toprule
Component & Model \\
\midrule
Rubric proposal & Qwen3.8-Max, DeepSeek-V4.1-Flash \\
Rubric review & DeepSeek-V4.1-Flash \\
Evidence localization and text evaluation & Qwen3.8-Flash \\
Visual criterion evaluation & DeepSeek-V4.1-Flash \\
Audio evaluation & Qwen3.8-Omni-Flash \\
Craft evaluation & Qwen3.8-Flash \\
Prompt refinement & Qwen3.8-Flash \\
\bottomrule
\end{tabular}
\end{table}

\subsection{Rubric Construction and Evaluation}
\label{app:rubric-schema}
\label{app:rubric-example}
\label{app:rubric-stage}
\label{app:prompts-construction}
\label{app:prompts-judge}
\label{app:scoring-rules}
\paragraph{Rubric representation.} Each request-specific criterion links a user requirement to its source, acceptance condition, and evidence requirements. Related criteria at different stages share the underlying requirement but use stage-specific evidence. Table~\ref{tab:rubric-example} shows why a temporal transition must be evaluated as a whole: a screen that is already illuminated does not establish that it lights up.

\begin{table}[H]
\centering\small
\caption{Example criterion from the frozen product launch rubric (translated).}
\label{tab:rubric-example}
\begin{tabular}{@{}p{0.23\linewidth}p{0.72\linewidth}@{}}
\toprule
Component & Description \\
\midrule
Original request & The large screen lights up and displays a product animation. \\
Atomic requirement & The large screen lights up. \\
Acceptance condition & A large screen is visible and changes from dark to illuminated. An already illuminated screen is insufficient. \\
Evidence & Visual observations of the screen over time. \\
Challenge question & Does the screen remain illuminated without showing the requested transition? \\
\bottomrule
\end{tabular}
\end{table}

\paragraph{Evidence and scoring.} The Judge uses the evidence channels in Table~\ref{tab:app-evidence-routing} to assess each frozen criterion. The visual quality dimensions and aspects used for Craft are listed in Table~\ref{tab:app-craft-dimensions}. The scoring and aggregation rules follow Section~\ref{sec:score}; challenge questions guide evidence collection without adding scoring terms.

\begin{table}[H]
\centering\small
\caption{Representative evidence and evaluation methods for different criterion types.}
\label{tab:app-evidence-routing}
\begin{tabular}{@{}p{0.25\linewidth}p{0.39\linewidth}p{0.29\linewidth}@{}}
\toprule
Criterion type & Evidence & Evaluation method \\
\midrule
Subject and appearance & Relevant frames and reference images & Visual evaluation \\
Actions and transitions & Temporal video observations & Visual evaluation \\
Text and numerical facts & Visible text and source materials & Visual and text evaluation \\
Speech and sound & Audio segments and reference audio & Audio evaluation \\
Delivery specifications & Measured video properties & Programmatic checks \\
Prompt and process & Prompt excerpts and execution records & Text evaluation \\
\bottomrule
\end{tabular}
\end{table}

\begin{figure}[H]
\centering
\includegraphics[width=0.90\linewidth]{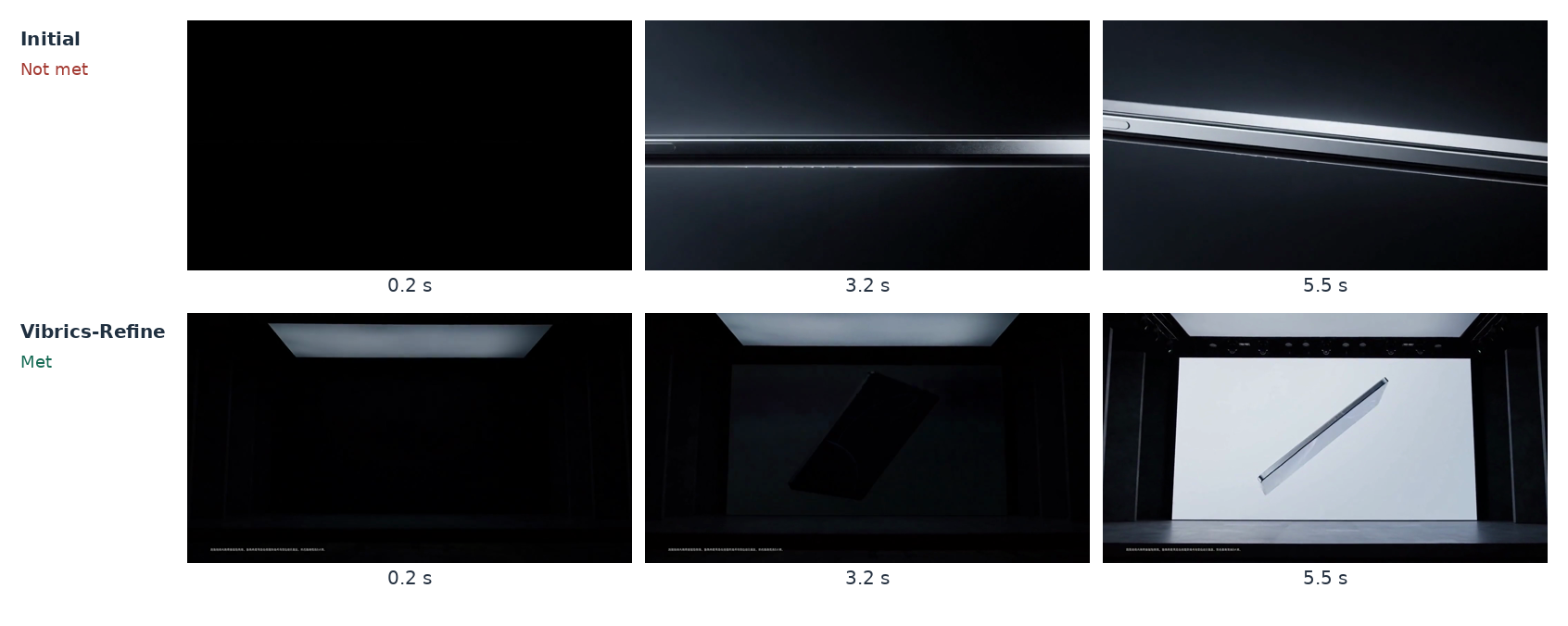}
\caption{Evidence for the screen activation criterion in the product launch example (MiniMax-H3, Structured Skill). The initial video directly presents the device, while the refined video shows the stage display changing from dark to illuminated. The two rows use frames extracted from the actual generated videos at the same timestamps.}
\label{fig:app-screen-evidence}
\end{figure}

\paragraph{Temporal evidence in practice.} The frozen rubric requires the stage display to change from dark to illuminated (Table~\ref{tab:rubric-example}). In the initial MiniMax-H3 video, produced with Structured Skill, the device is presented directly. The refined video shows the requested display activation (Figure~\ref{fig:app-screen-evidence}) and restores the spoken slogan, while the illuminated display affects the minimalist composition. The example illustrates why evaluation must distinguish the temporal requirement from visual quality.

\begin{table}[H]
\centering\small
\caption{Visual quality dimensions and their evaluation aspects in Craft.}
\label{tab:app-craft-dimensions}
\begin{tabular}{@{}p{0.32\linewidth}p{0.63\linewidth}@{}}
\toprule
Dimension & Evaluation aspects \\
\midrule
Rendering quality & Text rendering; material and boundary quality \\
Text presentation & Readability and occlusion; text hierarchy and consistency \\
Visual composition & Composition; color \\
Physical and motion quality & Physical plausibility; secondary motion \\
Cinematography & Shot duration and information density; changes in shot scale and transitions \\
Subject consistency & Identity consistency; clothing, prop, and logo details \\
Artifacts & Residual visual artifacts \\
\bottomrule
\end{tabular}
\end{table}

\paragraph{Core instructions.} The following summaries of the rubric and Judge prompts describe the key operations; complete prompts are provided in the implementation.
\begin{small}
\textbf{Rubric proposal.} Identify requirements in the original request and reference materials. Form independently assessable criteria with observable acceptance conditions, source anchors, and evidence requirements. Separate requirements that can fail independently, preserving essential semantic relations. Record measurable delivery specifications separately.\\[3pt]
\textbf{Rubric fusion and refinement.} Merge overlapping proposals and resolve differences against the original inputs. Recover omitted requirements, clarify ambiguous conditions, verify reference facts, and remove redundant criteria. Use construction examples to refine how criteria are assessed, not to introduce unsupported requirements. Form challenge questions for plausible incorrect realizations.\\[3pt]
\textbf{Criterion evaluation.} Examine the evidence required by the frozen criterion. Inspect relevant video intervals, reference materials, or other evidence as appropriate. Apply the acceptance condition or scoring anchors without changing the criterion. Distinguish observed violations from insufficient evidence, and record the judgment and supporting observations.
\end{small}
\subsection{Holistic Evaluation}
\label{app:holistic-implementation}
The holistic evaluator combines the original request, reference media, the shared rubric, criterion findings, and audiovisual observations. Its instructions draw on the expert preference analysis and emphasize the intended viewing experience rather than a count of satisfied requirements.

\paragraph{Intent understanding.} Before reviewing the candidate videos, the agent establishes the creative purpose, audience, important requirements, and acceptable variation in expression. The same interpretation is used for all candidates of a request.

\paragraph{Holistic reasoning.} The agent inspects video segments and audio in temporal context and relates local observations to the overall experience. It considers the contribution of content, style, composition, motion, and sound, including positive expressive choices and consequential failures. It uses criterion judgments as evidence, rather than treating their aggregated score as the overall judgment.

\paragraph{Comparative judgment.} Candidate assessments are reviewed jointly, and the agent considers close comparisons under different presentation orders. Additional evidence resolves consequential disagreements. Overall ratings may be tied; the comparative procedure further orders candidates with the same rating using the collected evidence and, where needed, the available structured score. We report both the overall ratings and the final comparative ordering in Table~\ref{tab:holistic-models}.

\subsection{Diagnosis-Guided Refinement}
\label{app:refiner-implementation}
The production plan contains a global description of persistent scene, subject, and style properties, followed by events specifying actions, shots, and audio over the available duration. Figure~\ref{fig:app-temporal-plan} shows an example.

\paragraph{Core instructions.} The following summary describes the Refiner's production planning instructions.
\begin{small}
\textbf{Diagnosis.} Identify unmet requirements and successful production choices from the original request, previous prompt and video, and diagnostic evidence. Inspect relevant evidence as needed.\\[3pt]
\textbf{Refinement.} Coordinate content, actions, composition, camera motion, and audio within the available duration. Preserve explicit requirements and supported facts, while exercising creative judgment for discretionary production choices. Produce a global description and temporal events for the final generation prompt.
\end{small}
\section{Benchmark Data and Protocols}
\label{app:configuration}
\subsection{Dataset Composition}
\label{app:dataset-composition}
Table~\ref{tab:bank-full} summarizes request composition. Delivery specifications include durations of 5, 10, or 15 seconds, aspect ratios of 16:9, 9:16, or 1:1, and a target resolution of 720p.

\begin{table}[H]
\centering\small
\caption{Composition of the user requests and reference materials. Input types, scenarios, and requested actions are reported as percentages of requests; media shares are percentages of attached items.}
\label{tab:bank-full}
\begin{minipage}[t]{0.37\linewidth}\centering
\vspace{0pt}
\setlength{\tabcolsep}{2.3pt}
\begin{tabular}[t]{@{}lr@{}}
\toprule
Scenario & Share (\%) \\
\midrule
Advertising and marketing & 11.25 \\
Short drama & 10.42 \\
Motion graphics and UI & 8.75 \\
Popular science & 8.75 \\
Dance and music video & 8.75 \\
Education and training & 7.50 \\
Video editing & 6.25 \\
Camera movement & 6.25 \\
Corporate and business & 5.83 \\
Travel and lifestyle & 5.42 \\
Entertainment and culture & 5.00 \\
Public service & 5.00 \\
News & 5.00 \\
Healthcare & 4.17 \\
Frame-conditioned & 1.67 \\
\bottomrule
\end{tabular}
\end{minipage}
\hfill
\begin{minipage}[t]{0.325\linewidth}\centering
\vspace{0pt}
\setlength{\tabcolsep}{2.3pt}
\begin{tabular}[t]{@{}lr@{}}
\toprule
Input type & Share (\%) \\
\midrule
Text only & 38.33 \\
Documents & 18.75 \\
Reference images or videos & 14.17 \\
Source videos & 10.83 \\
Mixed inputs & 7.50 \\
Audio & 4.58 \\
Links & 4.17 \\
First or last frames & 1.67 \\
\midrule
Requested action & Share (\%) \\
\midrule
Direct generation & 75.83 \\
Edit or composite & 15.83 \\
Effect enhancement & 8.33 \\
\bottomrule
\end{tabular}
\end{minipage}
\hfill
\begin{minipage}[t]{0.29\linewidth}\centering
\vspace{0pt}
\setlength{\tabcolsep}{2.3pt}
\begin{tabular}[t]{@{}lr@{}}
\toprule
Attached media & Share (\%) \\
\midrule
Document or other file & 30.81 \\
Reference image & 26.74 \\
Reference video & 18.02 \\
Reference audio & 12.21 \\
Link & 8.72 \\
First frame & 2.33 \\
Last frame & 1.16 \\
\bottomrule
\end{tabular}
\end{minipage}
\end{table}

\subsection{Pipeline Configuration}
\label{app:config}
Direct forwards the original request. Structured Skill (instruction-based rewriting), SCMAPR (multi-agent refinement), and APE (structured planning and retrieval) use Qwen3.7-Max; VPO uses the learned prompt optimizer VPO-5B. The five video generators are Wan~2.7, HappyHorse, LTX~2.5, MiniMax-H3, and Seedance.

\paragraph{APE.}\label{app:ape} APE is a tool-using rewriter that normalizes delivery constraints and routes requests to text-only or reference-grounded planning. When additional grounding is needed, it parses supplied materials and retrieves relevant text or images. The retained information is used to construct a structured plan specifying content, shots, camera behavior, audio, and temporal organization. The plan is compiled into a generation prompt and checked for consistency with the requested constraints. 

\paragraph{Reproducibility.}\label{app:manifests}\label{app:repro} The evaluation resources include reviewed requests, frozen rubrics, prompts, generated videos, available process traces, criterion judgments, anonymized human ratings, and aggregation and audit scripts. Configurations specify reference materials, generation settings, and evaluator versions. The implementation is available at \url{https://anonymous.4open.science/r/vibrics-523B/}.

\subsection{Expert Evaluation Protocols}
\label{app:annotation-protocol}
\paragraph{Video ratings.} Two experts independently rate videos from 120 requests with access to the original requests and reference media. The candidate order is randomized and pipeline identities are hidden. Request fulfillment, visual quality, and overall satisfaction are rated on a 0--10 scale, with overall satisfaction elicited independently. Optional qualitative annotations include failure tags, notes, and best/worst selections. The 120 requests prioritize complete annotation coverage, with a fixed request-identifier ordering for equally covered requests; selection does not use evaluator performance. For video-level alignment, duplicate video content within a request is counted once.

\paragraph{Agreement metrics.} Correlations and ordering accuracy are calculated within requests and averaged over valid expert comparisons, then over requests. Expert-specific columns average over requests for which the respective metric is defined. For ordering accuracy, only pairs with unequal reference ratings are compared; a tied prediction counts as incorrect. Inter-expert agreement uses valid paired ratings, with each expert serving as the reference in turn.

\paragraph{Rubric and criterion audit.} Experts first assess whether a frozen criterion is supported by the request or its reference media, then independently judge its corresponding instance without seeing the automatic decision. For the consensus comparison, both experts must provide determinate, agreeing judgments and a comparable machine decision must be available; not-applicable decisions are excluded. A separate audit covers judgments at the prompt, process, and video stages.

\paragraph{Diagnostic report evaluation.} Experts assess whether each report identifies the generated video's most important problem. Of the 1,000 reports, 89.6\% meet this criterion. Examples in Appendix~\ref{app:report-cases} illustrate the supporting criterion evidence.

\section{Additional Evaluation Results}
\label{app:validation}
\subsection{Expert Validation and Alignment}
\label{app:items}
\label{app:human}
\label{app:baseline-results}
All main-table results use 120 requests.
Experts audit over 1,000 criterion instances. Both retain over 97\% of the reviewed criteria. Vibrics achieves 85.3\% agreement with expert consensus and a macro F1 of 0.76. Agreement is approximately 80\% or higher at each pipeline stage.

Table~\ref{tab:reliability-5gen} reports agreement with the corresponding expert dimensions and overall ratings on 120 requests.

\begin{table}[H]
\centering\small
\caption{Human alignment for each Vibrics score. Correlations are multiplied by 100; Order Acc. is in percent. Human $\tau$ denotes inter-expert agreement.}
\label{tab:reliability-5gen}
\label{tab:human-iaa}
\begin{tabular}{@{}lrrrrr@{}}
\toprule
Score & Kendall & Spearman & Pearson & Order Acc. & Human $\tau$ \\
\midrule
Fulfillment & 46.00 & 56.85 & 63.56 & 70.91 & 49.85 \\
Craft & 31.37 & 40.50 & 43.99 & 66.16 & 38.40 \\
Utility & 45.02 & 57.44 & 63.65 & 73.99 & 54.24 \\
\bottomrule
\end{tabular}
\end{table}

\subsection{Effects and Stability of Rubric Guidance}
\label{app:agent-evaluation}
\paragraph{Rubric guidance and aggregation.} In the matched-candidate experiment, Codex produces a single overall rating, while Codex + Vibrics uses the rubric and criterion-level evidence to form an independent overall rating. The criterion aggregation condition computes a structured score from Fulfillment and Craft. Table~\ref{tab:agent-complete} reports overall preference and visual quality alignment on the common candidate set. Both rubric-based variants improve ordering accuracy over free-form evaluation across the two backbones, while their relative performance varies by model.

\begin{table}[H]
\centering\small
\caption{Matched-candidate comparison of Codex, Codex + Vibrics, and criterion aggregation. Correlations are multiplied by 100; ordering accuracy (Acc.) is in percent.}
\label{tab:agent-complete}\label{tab:craft-alignment}
\setlength{\tabcolsep}{2.7pt}
\begin{tabular*}{\linewidth}{@{\extracolsep{\fill}}lrrrrrrrr@{}}
\toprule
 & \multicolumn{4}{c}{Overall preference} & \multicolumn{4}{c}{Visual quality} \\
\cmidrule(lr){2-5}\cmidrule(lr){6-9}
Evaluation method & $\tau_b$ & $\rho$ & $r$ & Acc. & $\tau_b$ & $\rho$ & $r$ & Acc. \\
\midrule
\multicolumn{9}{@{}l}{\emph{Qwen3.8-Max}} \\
Codex & 41.00 & 49.00 & 55.00 & 56.85 & 22.00 & 26.00 & 27.00 & 48.90 \\
Codex + Vibrics & 40.00 & 51.00 & 57.00 & 67.76 & 21.00 & 27.00 & 26.00 & 58.95 \\
Criterion aggregation & 39.00 & 50.00 & 58.00 & 69.79 & 17.00 & 22.00 & 22.00 & 57.15 \\
\midrule
\multicolumn{9}{@{}l}{\emph{Qwen3.8-Flash}} \\
Codex & 40.00 & 49.00 & 56.00 & 61.33 & 24.00 & 29.00 & 30.00 & 54.36 \\
Codex + Vibrics & 45.00 & 57.00 & 62.00 & 71.70 & 23.00 & 29.00 & 29.00 & 61.31 \\
Criterion aggregation & 38.00 & 48.00 & 58.00 & 69.31 & 21.00 & 27.00 & 27.00 & 59.46 \\
\bottomrule
\end{tabular*}
\end{table}

\paragraph{Evaluation stability.} Across three evaluations per candidate on a ten-point scale, free-form evaluation and criterion aggregation have mean score standard deviations of 0.48 and 0.13, respectively.

\subsection{Robustness Across Models}
\label{app:component-robustness}
Table~\ref{tab:component-robustness} compares rubric construction and Judge replacements with audio evaluation and programmatic checks fixed. The second panel replaces visual evaluators under the same rubrics, judgment prompts, media sampling, and evaluation protocol. The results characterize alternative evaluator configurations; the models used for the benchmark are listed in Appendix~\ref{app:model-selection}.

\begin{table}[H]
\centering\small
\caption{Robustness across model configurations. Columns report ordering accuracy (\%) against expert fulfillment, visual quality, and overall preferences. Each panel uses its own shared experimental setting. Bold denotes the best result in each column within a panel.}
\label{tab:component-robustness}
\label{tab:visual-robustness}
\begin{tabular}{@{}llrrr@{}}
\toprule
\multicolumn{2}{@{}l}{Model configuration} & F & C & U \\
\midrule
\multicolumn{5}{@{}l}{\textit{Rubric construction and Judge replacement}} \\
Construction & Judge & & & \\
Qwen3.8-Max & Qwen3.8-Max & 56.60 & 60.10 & \textbf{73.47} \\
Qwen3.8-Max & Qwen3.8-Flash & \textbf{59.00} & 60.04 & 72.78 \\
Qwen3.8-Flash & Qwen3.8-Flash & 58.05 & \textbf{60.52} & 70.94 \\
\midrule
\multicolumn{5}{@{}l}{\textit{Visual evaluator replacement}} \\
\multicolumn{2}{@{}l}{Qwen3-VL-32B-Instruct} & 70.10 & 57.66 & 73.06 \\
\multicolumn{2}{@{}l}{Qwen3-VL-Plus} & 73.82 & 58.73 & 74.40 \\
\multicolumn{2}{@{}l}{DeepSeek-V4.1-Flash} & \textbf{75.64} & \textbf{64.13} & \textbf{77.26} \\
\bottomrule
\end{tabular}
\end{table}

\subsection{Holistic Evaluation and Preference Analysis}
\label{app:holistic-results}
Table~\ref{tab:holistic-models} reports both overall ratings and comparative ordering for two evaluator configurations. Comparative evaluation distinguishes candidates with tied overall ratings. The similar ordering accuracies of the two configurations indicate that the benefit is not restricted to one verifier.

\begin{table}[H]
\centering\small
\caption{Human alignment for holistic evaluator configurations on 120 requests. Correlations are multiplied by 100; ordering accuracy is in percent.}
\label{tab:holistic-models}
\begin{tabular*}{\textwidth}{@{\extracolsep{\fill}}lrrrrrr@{}}
\toprule
Configuration & Kendall & Spearman & Pearson & Expert A & Expert B & Avg. \\
\midrule
Hybrid (overall rating) & 46.50 & 56.95 & 59.39 & 65.79 & 68.91 & 67.35 \\
Hybrid (comparative ordering) & 45.82 & 58.48 & 60.05 & 73.10 & 76.16 & 74.63 \\
DeepSeek (overall rating) & 46.72 & 57.23 & 59.73 & 65.94 & 69.06 & 67.50 \\
DeepSeek (comparative ordering) & 45.89 & 58.53 & 60.24 & 73.16 & 76.19 & 74.68 \\
\bottomrule
\end{tabular*}
\end{table}

We additionally examine three classes of comparisons: pairs with a strict preference shared by both experts (each overall rating differs by at least one point), pairs in that class generated by the same model, and pairs in which an expert's fulfillment and craft ratings favor different videos and the overall preference is strict. Table~\ref{tab:preference-diagnostic} reports the fraction of correctly ordered pairs, pooled across requests.

\begin{table}[H]
\centering\small
\caption{Ordering accuracy (\%) for diagnostic preference comparisons.}
\label{tab:preference-diagnostic}
\begin{tabular}{@{}lrrr@{}}
\toprule
Evaluator & Strong consensus & Same generator & Attribute conflict \\
\midrule
Utility & 83.38 & 76.71 & 65.57 \\
Holistic (DeepSeek) & 84.35 & 79.76 & 68.30 \\
Holistic (Hybrid) & 84.39 & 80.07 & 68.42 \\
\bottomrule
\end{tabular}
\end{table}

For the preference map (Figure~\ref{fig:human-preference}), we compare each pair within a request for each expert independently. We symmetrize the orientation of A and B so that the conditional proportions do not depend on the initial candidate order. Tied overall ratings remain in the denominator. Among pairs with identical attribute ratings, we report the fraction with distinct overall ratings. This analysis concerns task-conditioned preferences; it does not assume that the two attributes exhaust human aesthetic judgment.

\section{Detailed Benchmark Results}
\label{app:matrix}
\subsection{Complete Benchmark Results}
\label{app:ranking}
\begin{figure}[H]
\centering
\includegraphics[width=0.76\linewidth]{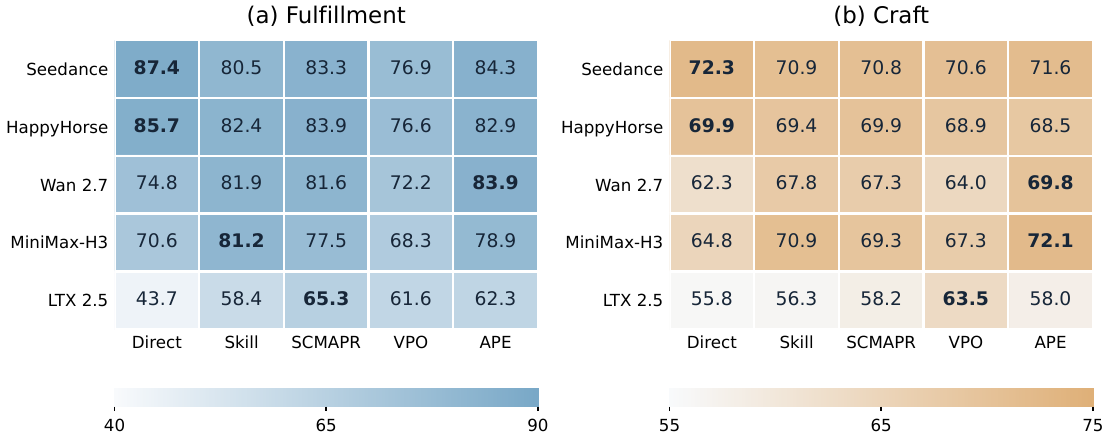}
\caption{Fulfillment and Craft on the human-annotated requests. The separate scores reveal differences between request satisfaction and visual quality.}
\label{fig:attribute-matrices}
\end{figure}

To compare components, we average scores over the other component within each request and compare systems on common requests, counting ties as half a win. Table~\ref{tab:full-winrate} reports mean win rates over the full benchmark. Tables~\ref{tab:fcu-matrix} and~\ref{tab:holistic-matrix} provide structured, holistic, and human evaluation matrices. Figure~\ref{fig:attribute-matrices} separates Fulfillment and Craft on the annotated requests, and Table~\ref{tab:gen-roundrobin} gives pairwise generator Utility win rates.

\begin{table}[H]
\centering\small
\caption{Mean pairwise win rates (\%) on the full benchmark. Bold and underline indicate first and second place.}
\label{tab:full-winrate}
\begin{minipage}{0.46\textwidth}\centering
\begin{tabular}{@{}lrr@{}}
\toprule
Prompt source & Utility & Holistic \\
\midrule
APE & \textbf{63.96} & \textbf{67.19} \\
Structured Skill & 58.28 & \underline{60.83} \\
SCMAPR & \underline{63.65} & 58.07 \\
VPO & 35.10 & 28.85 \\
Direct & 29.01 & 35.05 \\
\bottomrule
\end{tabular}
\end{minipage}\hfill
\begin{minipage}{0.46\textwidth}\centering
\begin{tabular}{@{}lrr@{}}
\toprule
Generator & Utility & Holistic \\
\midrule
Seedance & \textbf{78.83} & \textbf{76.51} \\
HappyHorse & \underline{71.36} & \underline{73.94} \\
MiniMax-H3 & 46.08 & 36.71 \\
Wan~2.7 & 51.75 & 59.05 \\
LTX~2.5 & 1.98 & 3.79 \\
\bottomrule
\end{tabular}
\end{minipage}
\end{table}

\begin{table}[H]
\centering\small
\caption{Structured evaluation matrices. Each entry reports mean $F/C/U$ on a 0--100 scale, with Utility computed using equal weights. Bold indicates the highest value of each score for a generator.}
\label{tab:fcu-matrix}\label{tab:bench-matrix}
\setlength{\tabcolsep}{3pt}
\renewcommand{\arraystretch}{1.12}
\resizebox{\textwidth}{!}{%
\begin{tabular}{@{}lccccc@{}}
\toprule
Generator & Direct & Skill & SCMAPR & VPO & APE \\
\midrule
\multicolumn{6}{@{}l}{\textit{Human-annotated requests}} \\
Seedance & \textbf{87.37} / \textbf{72.26} / \textbf{79.82} & 80.54 / 70.92 / 75.73 & 83.34 / 70.77 / 77.05 & 76.94 / 70.63 / 73.79 & 84.28 / 71.63 / 77.96 \\
HappyHorse & \textbf{85.66} / \textbf{69.94} / \textbf{77.80} & 82.42 / 69.37 / 75.90 & 83.90 / 69.87 / 76.89 & 76.56 / 68.89 / 72.73 & 82.88 / 68.46 / 75.67 \\
MiniMax-H3 & 70.60 / 64.83 / 67.72 & \textbf{81.20} / 70.88 / \textbf{76.04} & 77.53 / 69.29 / 73.41 & 68.27 / 67.34 / 67.80 & 78.90 / \textbf{72.08} / 75.49 \\
Wan~2.7 & 74.81 / 62.26 / 68.53 & 81.93 / 67.80 / 74.86 & 81.64 / 67.26 / 74.45 & 72.15 / 63.95 / 68.05 & \textbf{83.90} / \textbf{69.84} / \textbf{76.87} \\
LTX~2.5 & 43.72 / 55.80 / 49.76 & 58.44 / 56.35 / 57.40 & \textbf{65.35} / 58.23 / 61.79 & 61.62 / \textbf{63.50} / \textbf{62.56} & 62.33 / 58.01 / 60.17 \\
\midrule
\multicolumn{6}{@{}l}{\textit{Full benchmark}} \\
Seedance & \textbf{86.85} / \textbf{72.32} / \textbf{79.59} & 79.91 / 71.00 / 75.45 & 82.84 / 70.32 / 76.58 & 74.64 / 69.91 / 72.27 & 82.39 / 70.30 / 76.34 \\
HappyHorse & \textbf{83.26} / 69.63 / 76.45 & 81.68 / 69.66 / 75.67 & 82.61 / \textbf{70.34} / \textbf{76.47} & 73.57 / 69.11 / 71.34 & 80.91 / 68.13 / 74.52 \\
MiniMax-H3 & 68.57 / 64.39 / 66.48 & \textbf{79.99} / 70.91 / \textbf{75.45} & 76.79 / 70.15 / 73.47 & 67.91 / 67.45 / 67.68 & 77.81 / \textbf{71.41} / 74.61 \\
Wan~2.7 & 73.96 / 62.69 / 68.33 & 81.99 / 68.53 / 75.26 & 80.01 / 67.78 / 73.89 & 70.45 / 65.06 / 67.76 & \textbf{82.10} / \textbf{69.55} / \textbf{75.83} \\
LTX~2.5 & 43.39 / 56.24 / 49.81 & 57.38 / 55.99 / 56.68 & \textbf{64.11} / 59.06 / \textbf{61.59} & 59.59 / \textbf{62.24} / 60.91 & 61.31 / 56.28 / 58.80 \\
\bottomrule
\end{tabular}}
\end{table}

\begin{table}[H]
\centering\small
\caption{Holistic and human evaluation matrices (0--100). Entries on the annotated requests report holistic/human ratings; full benchmark entries report holistic ratings.}
\label{tab:holistic-matrix}
\setlength{\tabcolsep}{4pt}
\begin{tabular*}{\textwidth}{@{\extracolsep{\fill}}lccccc@{}}
\toprule
Generator & Direct & Skill & SCMAPR & VPO & APE \\
\midrule
\multicolumn{6}{@{}l}{\textit{Human-annotated requests}} \\
Seedance & \textbf{57.50} / \textbf{61.47} & 50.48 / 53.51 & 51.93 / 54.37 & 46.19 / 52.94 & 53.83 / 59.07 \\
HappyHorse & \textbf{54.96} / \textbf{57.88} & 50.29 / 52.48 & 51.38 / 54.69 & 44.67 / 52.08 & 51.92 / 54.98 \\
MiniMax-H3 & 37.75 / 39.97 & \textbf{47.46} / 51.77 & 44.33 / 51.56 & 38.46 / 43.90 & 46.42 / \textbf{52.95} \\
Wan~2.7 & 44.12 / 39.65 & 50.46 / 46.35 & 47.33 / 45.67 & 41.12 / 40.44 & \textbf{52.29} / \textbf{52.83} \\
LTX~2.5 & 21.42 / 14.83 & 32.00 / 23.65 & \textbf{36.83} / \textbf{32.94} & 34.04 / 31.92 & 36.54 / 29.06 \\
\midrule
\multicolumn{6}{@{}l}{\textit{Full benchmark}} \\
Seedance & \textbf{58.17} & 50.49 & 52.25 & 45.21 & 52.92 \\
HappyHorse & \textbf{53.79} & 50.75 & 50.44 & 43.60 & 51.12 \\
MiniMax-H3 & 37.25 & \textbf{48.17} & 44.52 & 38.77 & 46.58 \\
Wan~2.7 & 42.85 & 51.60 & 46.38 & 40.73 & \textbf{52.35} \\
LTX~2.5 & 21.10 & 32.06 & 35.77 & 33.23 & \textbf{35.83} \\
\bottomrule
\end{tabular*}
\end{table}

\begin{table}[H]
\centering\small
\caption{Pairwise generator Utility win rates (row over column, \%). HH: HappyHorse; MM: MiniMax-H3; Seed: Seedance.}
\label{tab:gen-roundrobin}
\setlength{\tabcolsep}{2.8pt}
\begin{minipage}[t]{0.485\linewidth}\centering
\textit{Full benchmark}\par\smallskip
\begin{tabular}{@{}lccccc@{}}
\toprule
Generator & Wan & HH & MM & LTX & Seed \\
\midrule
Wan & -- & 31.04 & 56.25 & 97.92 & 21.77 \\
HH & 68.96 & -- & 74.58 & 99.17 & 42.74 \\
MM & 43.75 & 25.42 & -- & 95.00 & 20.16 \\
LTX & 2.08 & 0.83 & 5.00 & -- & 0.00 \\
Seed & 78.23 & 57.26 & 79.84 & 100.00 & -- \\
\bottomrule
\end{tabular}
\end{minipage}
\hfill
\begin{minipage}[t]{0.485\linewidth}\centering
\textit{Human-annotated requests}\par\smallskip
\begin{tabular}{@{}lccccc@{}}
\toprule
Generator & Wan & HH & MM & LTX & Seed \\
\midrule
Wan & -- & 27.50 & 56.67 & 97.50 & 20.00 \\
HH & 72.50 & -- & 77.50 & 99.17 & 45.88 \\
MM & 43.33 & 22.50 & -- & 95.00 & 21.18 \\
LTX & 2.50 & 0.83 & 5.00 & -- & 0.00 \\
Seed & 80.00 & 54.12 & 78.82 & 100.00 & -- \\
\bottomrule
\end{tabular}
\end{minipage}
\end{table}

\subsection{Rewriting Effects and Requirement Preservation}
\label{app:component-analysis}
\paragraph{Rewriting gains.} For each generator, we compare each rewriter with Direct on requests with both scores, then average across the four rewriters. Table~\ref{tab:rewrite-gains} reports gains on the annotated requests and the full benchmark. Both automatic evaluations recover the same generator-level trend as expert ratings.

\begin{table}[H]
\centering\small
\caption{Mean paired score changes relative to Direct (0--100 scale).}
\label{tab:rewrite-gains}
\begin{tabular}{@{}lrrrrr@{}}
\toprule
 & \multicolumn{3}{c}{Human-annotated requests} & \multicolumn{2}{c}{Full benchmark} \\
\cmidrule(lr){2-4}\cmidrule(lr){5-6}
Generator & Utility & Holistic & Human & Utility & Holistic \\
\midrule
Seedance & -3.88 & -6.96 & -6.46 & -4.50 & -8.00 \\
HappyHorse & -2.51 & -5.40 & -4.32 & -1.95 & -4.81 \\
MiniMax-H3 & +5.47 & +6.42 & +10.08 & +6.33 & +7.26 \\
Wan~2.7 & +5.03 & +3.68 & +6.68 & +4.86 & +4.91 \\
LTX~2.5 & +10.72 & +13.44 & +14.56 & +9.68 & +13.12 \\
\bottomrule
\end{tabular}
\end{table}

Across the 20 comparisons, the average absolute changes on annotated requests are 8.42 and 3.12 points for machine-rated Fulfillment and Craft and 9.39 and 3.46 points for human-rated Fulfillment and Craft. On the full benchmark, the automatic changes are 8.32 and 3.12 points, respectively.

\noindent\begin{minipage}[t]{0.47\linewidth}
\vspace{0pt}
\paragraph{Requirement preservation.} Figure~\ref{fig:prompt-absence} shows the proportion of requirements judged absent from prompts for each prompt source. Direct forwards the original request and serves as a reference; its nonzero measured absence rate is not interpreted as rewriting loss. Video-stage judgments separately assess whether preserved requirements are realized.
\end{minipage}\hfill
\begin{minipage}[t]{0.49\linewidth}
\vspace{0pt}\centering
\includegraphics[width=0.98\linewidth]{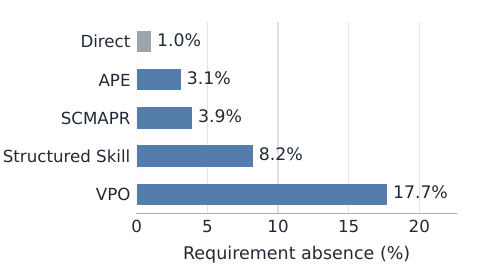}
\captionof{figure}{Measured prompt-stage requirement absence by prompt source.}
\label{fig:prompt-absence}
\end{minipage}\par

\section{Refinement Protocols and Results}
\label{app:refine-results}
\subsection{Experimental Protocol and Baselines}
\label{app:refine-protocol}
The refinement evaluation uses 300 initial videos from 20 requests, five prompt sources, and three generators. All methods start from the same initial prompt and, when required, the corresponding video. VQQA~\citep{vqqa2026} and VISTA~\citep{vista2025} are adapted to one regeneration per initial video, retaining their respective feedback mechanisms. VQQA uses video frames; VISTA also uses audio.

\paragraph{Comparison protocol.} The generator, duration, aspect ratio, generation settings, and candidate seed are fixed across methods. Vibrics scores use complete matched sets; external metrics cover all 300 sets.

\paragraph{Expert rankings.} Two experts independently rank the five regenerated videos in each of 120 comparison sets, using the original request, timestamped frames, and audio information. Tied candidates receive the average of their occupied ranks, first-place ties divide the first-place credit equally, and pairwise comparisons count ties as half a win. The two experts receive equal weight.

\subsection{Detailed Refinement Results}
\label{app:refine-analysis}
Table~\ref{tab:refine-human-detail} reports individual expert rankings and additional quality metrics. Inter-expert Kendall correlation is 0.587. Vibrics-Refine achieves expert pairwise win rates of 78.54\%, 70.42\%, 71.67\%, and 70.00\% against Resample, Free-form, VQQA, and VISTA, respectively.

\begin{table}[H]
\centering\small
\caption{Expert-specific rankings and additional VBench metrics. Top-1 and win rates are percentages. Win rate averages comparisons against the other four methods across both experts. Motion and Aes. denote motion smoothness and aesthetic quality (0--100).}
\label{tab:refine-human-detail}
\label{tab:refine-external-full}
\setlength{\tabcolsep}{2.6pt}
\renewcommand{\arraystretch}{1.10}
\begin{tabular*}{\textwidth}{@{\extracolsep{\fill}}lrrrrrrr@{}}
\toprule
 & \multicolumn{2}{c}{Mean rank $\downarrow$} & \multicolumn{2}{c}{Top-1 $\uparrow$} & Win rate $\uparrow$ & \multicolumn{2}{c}{VBench} \\
\cmidrule(lr){2-3}\cmidrule(lr){4-5}\cmidrule(lr){6-6}\cmidrule(lr){7-8}
Method & Expert 1 & Expert 2 & Expert 1 & Expert 2 & Both & Motion $\uparrow$ & Aes. $\uparrow$ \\
\midrule
Initial & -- & -- & -- & -- & -- & 98.68 & \textbf{53.60} \\
Resample & 3.80 & 3.75 & 5.42 & 2.92 & 30.57 & 98.73 & 53.29 \\
Free-form & 3.37 & 3.20 & 10.83 & 13.75 & 42.92 & 98.74 & 52.92 \\
VQQA & 2.92 & 3.01 & 11.67 & 12.50 & 50.89 & 98.78 & 52.25 \\
VISTA & 2.81 & 2.95 & 19.17 & 15.00 & 52.97 & \textbf{98.82} & 52.57 \\
Vibrics-Refine & \textbf{2.10} & \textbf{2.08} & \textbf{52.92} & \textbf{55.83} & \textbf{72.66} & 98.80 & 53.07 \\
\bottomrule
\end{tabular*}
\end{table}

\paragraph{Group results.} Table~\ref{tab:refine-generator-fc} reports generator-level Fulfillment, Craft, and equal-weight Utility. Table~\ref{tab:refine-prompt-utility} reports Utility by prompt source.

\begin{table}[H]
\centering\small
\caption{Refinement results by generator (0--100), with Utility computed using equal weights. Bold indicates the best result per generator and metric.}
\label{tab:refine-generator-fc}\label{tab:refine-group-utility}
\setlength{\tabcolsep}{2.8pt}
\begin{tabular*}{\linewidth}{@{\extracolsep{\fill}}lrrrrrrrrr@{}}
\toprule
 & \multicolumn{3}{c}{Wan 2.7} & \multicolumn{3}{c}{MiniMax-H3} & \multicolumn{3}{c}{LTX 2.5} \\
\cmidrule(lr){2-4}\cmidrule(lr){5-7}\cmidrule(lr){8-10}
Method & F & C & U & F & C & U & F & C & U \\
\midrule
Initial & 77.95 & 66.02 & 71.98 & 75.73 & 66.20 & 70.97 & 57.41 & 57.48 & 57.44 \\
Resample & 77.11 & 66.48 & 71.80 & 76.80 & 66.31 & 71.56 & 57.05 & 56.53 & 56.79 \\
Free-form & 80.86 & 65.80 & 73.33 & 83.38 & 67.82 & 75.60 & 65.30 & 58.38 & 61.84 \\
VQQA & 82.14 & 67.49 & 74.81 & 84.57 & 69.46 & 77.01 & 64.77 & 58.28 & 61.52 \\
VISTA & 83.46 & 68.20 & 75.83 & 82.42 & 70.07 & 76.25 & 69.05 & \textbf{61.65} & 65.35 \\
Vibrics-Refine & \textbf{90.48} & \textbf{71.14} & \textbf{80.81} & \textbf{89.80} & \textbf{72.21} & \textbf{81.00} & \textbf{74.92} & 60.69 & \textbf{67.81} \\
\bottomrule
\end{tabular*}
\end{table}

\begin{table}[H]
\centering\small
\caption{Refinement Utility by prompt source, averaged over matched sets.}
\label{tab:refine-prompt-utility}
\setlength{\tabcolsep}{4pt}
\begin{tabular*}{\linewidth}{@{\extracolsep{\fill}}lrrrrrr@{}}
\toprule
Prompt source & Initial & Resample & Free-form & VQQA & VISTA & Vibrics-Refine \\
\midrule
Direct & 60.93 & 61.90 & 69.79 & 69.92 & 72.52 & \textbf{75.96} \\
Structured Skill & 69.48 & 68.75 & 69.91 & 69.39 & 71.99 & \textbf{75.89} \\
SCMAPR & 69.18 & 67.77 & 70.46 & 72.40 & 72.20 & \textbf{78.01} \\
VPO & 63.66 & 65.17 & 70.13 & 70.93 & 70.55 & \textbf{75.69} \\
APE & 71.11 & 70.40 & 71.36 & 73.35 & 75.36 & \textbf{77.50} \\
\bottomrule
\end{tabular*}
\end{table}

\section{Diagnosis and Refinement Cases}
\label{app:report-cases}
\subsection{Evaluation and Diagnosis}
\label{app:case-c01}
\label{app:case-c02}
\paragraph{Evaluating multimodal requirements.} The sleeve dance request specifies a reference image, wardrobe, dance movements, camera progression, and guzheng accompaniment. APE preserves these requirements, and MiniMax-H3 realizes the main visual requirements, including the progression from the studio view to a sleeve close-up. The generated video has no audio track, so the accompaniment criterion fails independently of the visual judgments.

\begin{figure}[H]
\centering
\includegraphics[width=0.79\textwidth]{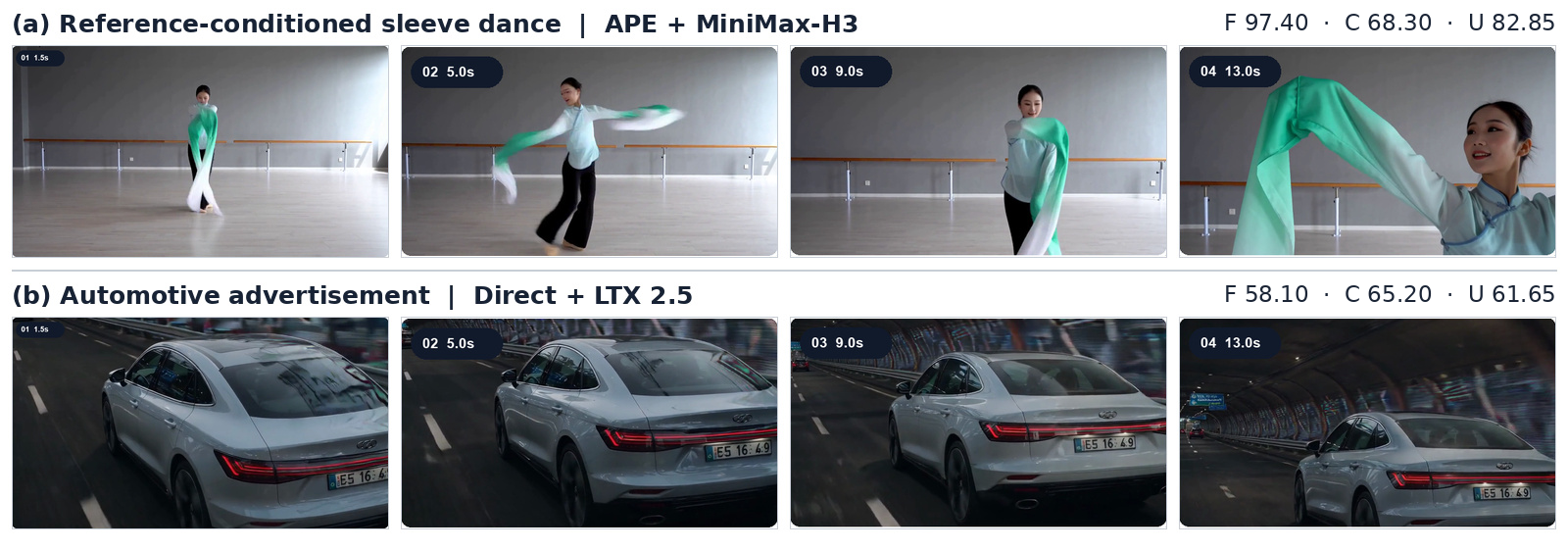}
\caption{Visual evidence for the sleeve dance and automotive advertisement cases. Audio evaluation identifies missing accompaniment in the former; the latter omits the requested identity and information display. Scores use the 0--100 scale.}
\label{fig:app-diagnostic-cases}
\end{figure}

\paragraph{Diagnosing unrealized requirements.} The automotive advertisement requests a BYD electric vehicle, a cyberpunk city, a drone-following view, range and acceleration information, and a closing brand logo. Direct forwards the request to LTX~2.5 unchanged. The video realizes the setting, camera motion, and tunnel light trails, but omits the vehicle identity, performance information, and closing logo. Figure~\ref{fig:app-diagnostic-cases} shows the supporting evidence. In both cases, all listed requirements are preserved in the prompt; the failed video criteria therefore identify unrealized requirements.

\subsection{Diagnosis-Guided Refinement}
\label{app:sports-refinement}
\paragraph{Sports advertisement: diagnosis.} The request specifies a complete sprint, slow-motion sweat effects, rhythmic music, and a branded closing shot. APE's initial prompt and process records preserve the start, sprint, finish line crossing, and closing freeze frame. The LTX~2.5 video focuses on running and omits the finish line crossing, so the diagnosis identifies an unrealized event rather than a missing instruction.

\begin{figure}[H]
\centering
\includegraphics[width=0.85\linewidth]{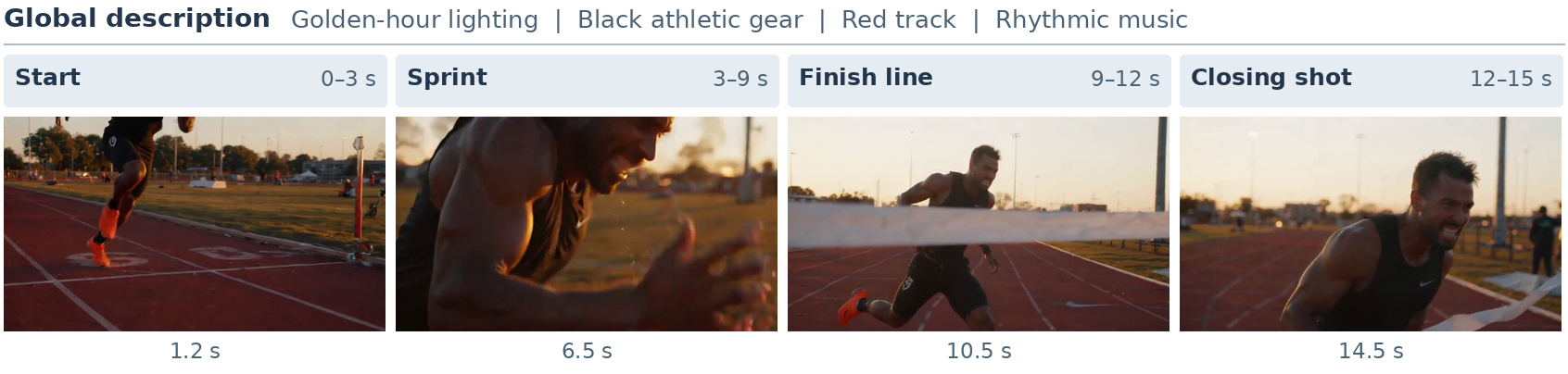}
\caption{Revised sports advertisement plan (LTX~2.5, APE) with frames from the refined video. Intervals specify the plan; frame timestamps indicate the observations.}
\label{fig:app-temporal-plan}
\end{figure}

\begin{figure}[H]
\centering
\includegraphics[width=0.75\textwidth]{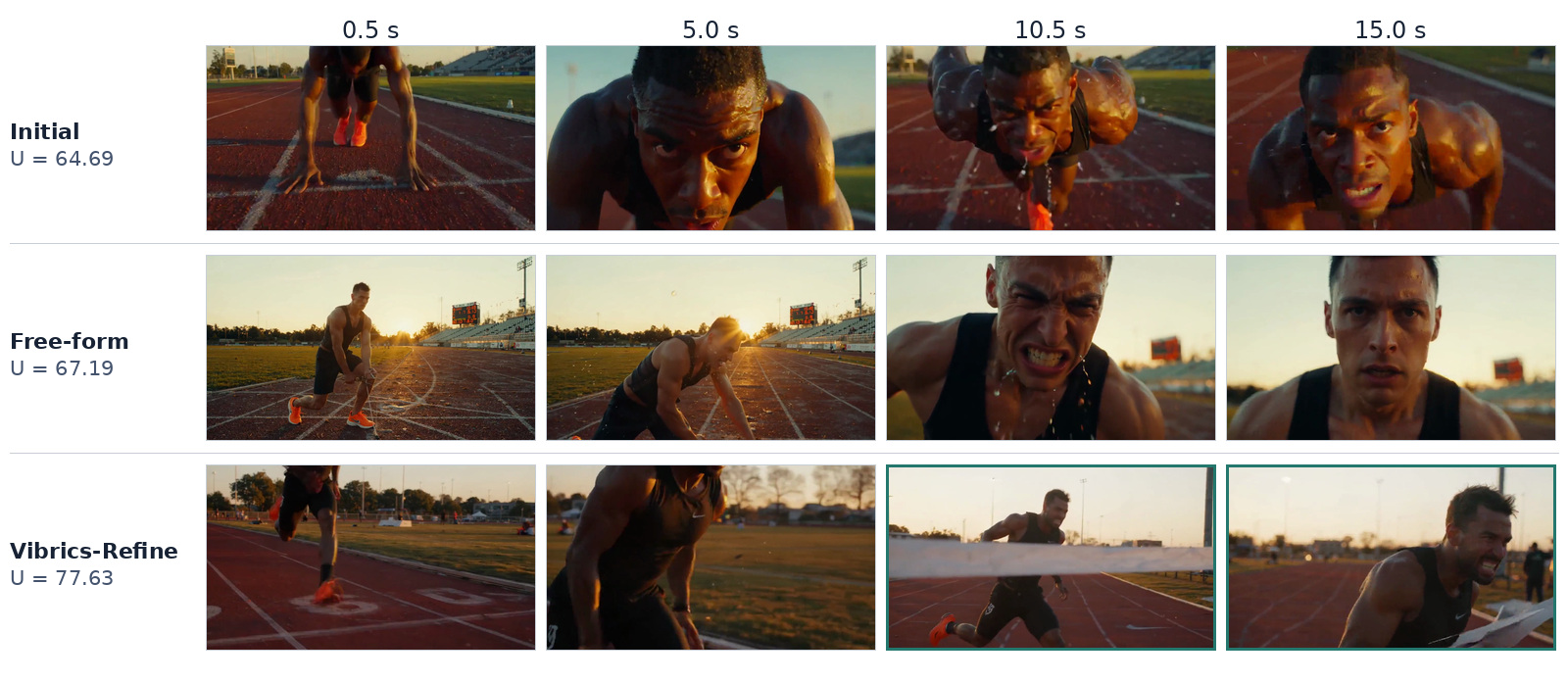}
\caption{Matched video frames: Initial and Free-form focus on running; Vibrics-Refine depicts the finish line crossing.}
\label{fig:app-sports-refinement}
\end{figure}

\paragraph{Refinement.} Vibrics-Refine allocates intervals to the start (0--3 s), sprint (3--9 s), finish (9--12 s), and closing shot (12--15 s), specifying the athlete breaking through the tape from a frontal viewpoint. Figure~\ref{fig:app-temporal-plan} shows the revised plan, and Figure~\ref{fig:app-sports-refinement} compares the initial, Free-form, and refined videos at matched timestamps.

\paragraph{Outcome.} The initial and Free-form videos fail all four selected criteria. Vibrics-Refine restores the finish line crossing, complete race progression, and Nike ending, while the requested freeze frame remains unmet. The initial, Free-form, and refined videos achieve $F/C/U$ scores of 64.38/65.00/64.69, 64.38/70.00/67.19, and 78.12/77.14/77.63, respectively.

\end{document}